\documentclass[10pt,twocolumn]{article}
\usepackage{microtype,graphicx,booktabs}
\usepackage{xcolor}
\usepackage{titlesec}
\usepackage[hyperfootnotes=false]{hyperref}
\hypersetup{colorlinks=true,allcolors=black,
  pdftitle={On Euler Spline Networks as Implicit Neural Representations},pdfauthor={Przemyslaw Musialski}}
\usepackage{times}
\usepackage[letterpaper,textheight=9.0in,hmargin=0.875in,top=67.31pt,
  headheight=10pt,headsep=10pt,footskip=25pt,columnsep=0.25in]{geometry}

\usepackage{caption}
\usepackage{subcaption}

\usepackage{natbib}
\usepackage{balance}
\AddToHook{env/thebibliography/end}{\label{p1:lastreference}}
\makeatletter
\AddToHook{cmd/bibitem/before}{%
  \if@firstcolumn
    \ifnum\value{page}=\getpagerefnumber{p1:lastreference}\relax
      \setlength{\itemsep}{4pt plus 1pt minus 2.5pt}%
      \balance
    \fi
  \fi}
\makeatother
\AddToHook{cmd/onecolumn/before}{\nobalance}
\usepackage{amsmath,amssymb,mathtools,amsthm}
\graphicspath{{figures/}}
\newtheoremstyle{paperstatement}{3pt plus 1pt}{3pt plus 1pt}%
  {\normalfont}{}{\itshape}{.}{.5em}{\thmname{#1}\thmnumber{ #2}\thmnote{ (#3)}}
\theoremstyle{paperstatement}
\newtheorem{theorem}{Theorem}
\newtheorem{corollary}{Corollary}
\newtheorem{proposition}{Proposition}
\theoremstyle{plain}
\DeclareRobustCommand{\statementref}[2]{\hyperref[#2]{#1~\ref*{#2}}}
\DeclareRobustCommand{\figref}[1]{\hyperref[#1]{Figure~\ref*{#1}}}
\DeclareRobustCommand{\panelref}[1]{\hyperref[#1]{panel~\subref*{#1}}}

\makeatletter
\def\maxwidth{\ifdim\Gin@nat@width>\linewidth\linewidth\else\Gin@nat@width\fi}
\def\maxheight{\ifdim\Gin@nat@height>\textheight\textheight\else\Gin@nat@height\fi}
\makeatother
\setkeys{Gin}{width=\maxwidth,height=\maxheight,keepaspectratio}
\hypersetup{bookmarksnumbered=true}
\DeclareRobustCommand{\numberref}[1]{\ref{#1}}
\newcommand{\sectionprefix}{}
\newcommand{\lasttableowner}{}
\newcommand{\appendixtable}[1]{%
  \def\tableowner{#1}%
  \ifx\tableowner\lasttableowner\else
    \setcounter{table}{0}\global\let\lasttableowner\tableowner
  \fi
  \renewcommand{\thetable}{\getrefnumber{#1}.\arabic{table}}%
  \renewcommand{\theHtable}{#1.\arabic{table}}}

\newcommand{\papertitle}{On Euler Spline Networks as Implicit Neural Representations}
\newcommand{\runningtitle}{On Euler Spline Networks as Implicit Neural Representations}

\makeatletter
\def\ps@paper{%
  \def\@oddhead{\small P. Musialski\hfil\itshape\runningtitle}%
  \let\@evenhead\@oddhead
  \def\@oddfoot{\hfil\thepage\hfil}%
  \let\@evenfoot\@oddfoot}
\makeatother
\titleformat{\section}{\large\bfseries\raggedright}{\sectionprefix\thesection.\space}{0pt}{}
\titleformat{\subsection}{\normalsize\bfseries\raggedright}{\thesubsection\space}{0pt}{}
\titleformat{\subsubsection}{\normalsize\scshape\raggedright}{\thesubsubsection\space}{0pt}{}
\titleformat{\paragraph}[runin]{\normalsize\bfseries}{\theparagraph}{1em}{}
\titlespacing*{\section}{0pt}{0.12in}{0.02in}
\titlespacing*{\subsection}{0pt}{0.10in}{0.01in}
\titlespacing*{\subsubsection}{0pt}{0.08in}{0.01in}
\titlespacing*{\paragraph}{0pt}{1.5ex plus 0.5ex minus 0.2ex}{1em}

\DeclareCaptionFont{unbroken}{\hyphenpenalty=10000}
\setcitestyle{authoryear,round,citesep={;},aysep={,},yysep={;}}

\begin{document}
\lefthyphenmin=2
\righthyphenmin=3
\setcounter{dbltopnumber}{1}
\setlength{\dbltextfloatsep}{12pt plus 2pt minus 2pt}
\setlength{\parskip}{3pt plus 2.5pt minus 0.5pt}
\abovedisplayskip=5pt plus 2pt minus 2pt
\belowdisplayskip=5pt plus 2pt minus 2pt
\abovedisplayshortskip=3pt plus 2pt
\belowdisplayshortskip=4pt plus 2pt minus 1pt
\flushbottom
\AddToHook{cmd/onecolumn/after}{%
  \raggedbottom
  \setlength{\parskip}{3pt plus 1pt minus 0.5pt}%
  \displaywidowpenalty=10000
  \brokenpenalty=10000
  \clubpenalty=10000}
\baselineskip=11.8pt
\emergencystretch=1em
\hyphenpenalty=100
\hyphenation{con-structions}
\jot=2pt
\finalhyphendemerits=1000000
\displaywidowpenalty=1000
\brokenpenalty=1200
\clubpenalty=500
\widowpenalty=10000
\newcommand{\statementbreaks}{%
  \clubpenalties 3 10000 10000 0\relax
  \postdisplaypenalty=300\relax}
\AddToHook{env/theorem/begin}{\statementbreaks}
\AddToHook{env/corollary/begin}{\statementbreaks}
\AddToHook{env/proposition/begin}{\statementbreaks}
\makeatletter
\renewcommand{\bibfont}{\raggedright\urlstyle{same}}
\Urlmuskip=0mu plus 1mu minus 0.3mu
\g@addto@macro\UrlBreaks{\do\a\do\b\do\c\do\d\do\e\do\f\do\g\do\h\do\i\do\j\do\k\do\l\do\m\do\n\do\o\do\p\do\q\do\r\do\s\do\t\do\u\do\v\do\w\do\x\do\y\do\z\do\0\do\1\do\2\do\3\do\4\do\5\do\6\do\7\do\8\do\9}
\makeatother
\twocolumn[
\begin{center}
\vskip 0.1in
{\Large\bfseries\papertitle\par}
\vskip 0.15in
\textbf{Przemyslaw Musialski}\par
\vskip 0.03in
{\small New Jersey Institute of Technology\par
przem@njit.edu\par}
\end{center}
\vskip 0.04in
]
\thispagestyle{plain}
\setcounter{dbltopnumber}{0}
\AddToHook{shipout/after}{\ifnum\value{page}=2\relax\setcounter{dbltopnumber}{1}\fi}
\suppressfloats[t]
\begin{figure}[t]
\setkeys{Gin}{height=\textheight,keepaspectratio}
\captionsetup{belowskip=5.156bp}
\centering
\includegraphics[width=\linewidth]{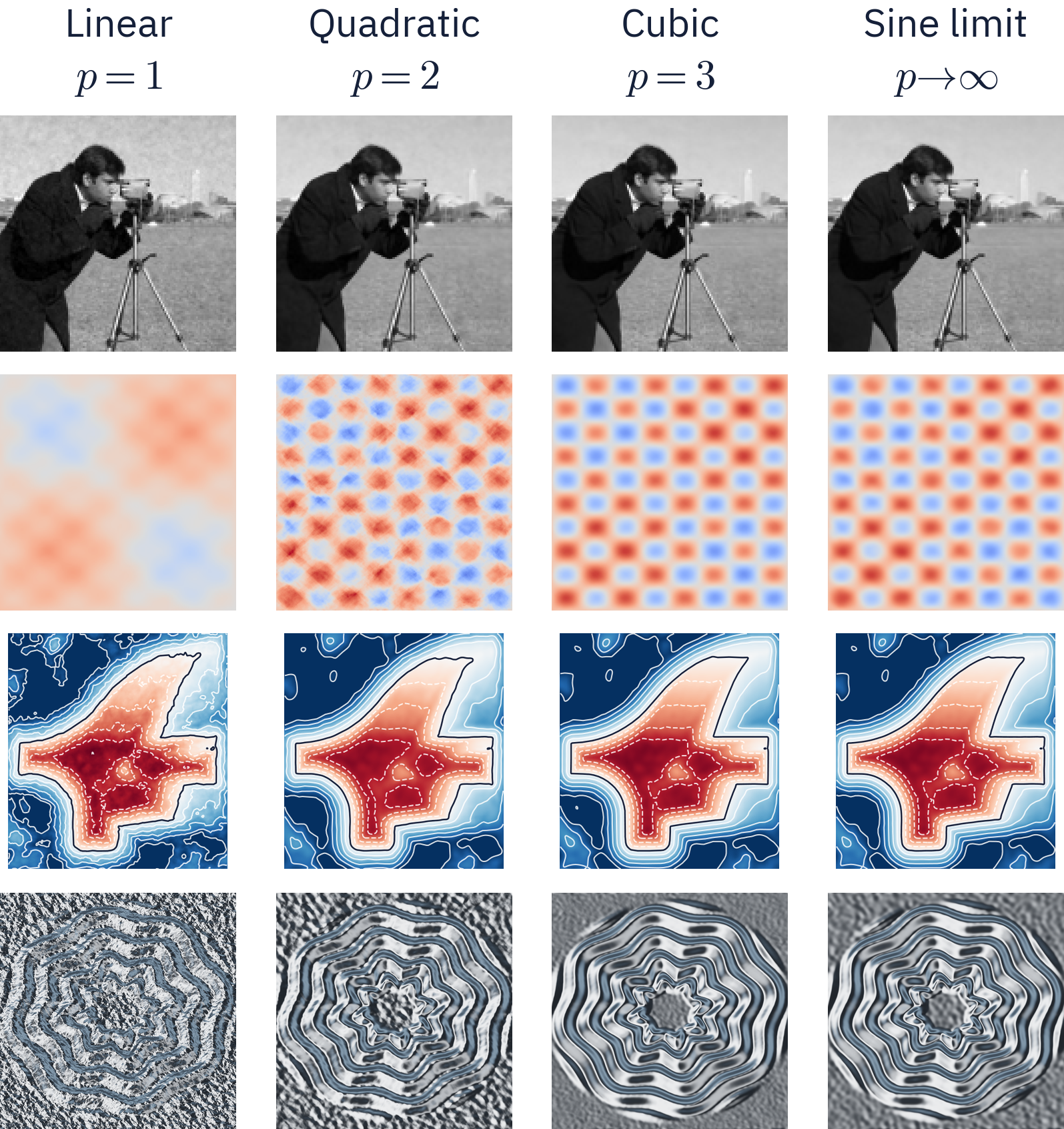}
\caption{Euler spline networks across polynomial degrees. Each row shows a different network trained with cubic Euler spline activations. Keeping its weights and biases fixed, we vary the activation from the periodic triangle through the quadratic and cubic Euler splines to the sinusoidal limit. From top to bottom, we show image reconstruction ($F_p$), the Helmholtz operator ($\mathcal{L}F_p=(\Delta+4\pi^2)F_p$), a section through an implicit field ($F_p|_{z=z_0}$), and ray casting of a relief ($a=F_p(x)$). Within each linear region the Laplacian vanishes, leaving $4\pi^2F_1$ in the second row. See \statementref{Section}{sec:payoff} and \statementref{Appendices}{app:direct-training} and \numberref{app:cubic-width}.}\label{fig:field}
\end{figure}

\phantomsection
\section*{Abstract}
\addcontentsline{toc}{section}{Abstract}

We develop a mathematical theory of Euler spline networks, a family of piecewise-polynomial implicit neural representations converging to sinusoidal representation networks (SIRENs) at fixed weights and biases. Repeated integration of a square wave generates the triangular, quadratic and higher-degree activations, preserving the fundamental and attenuating the overtones. We derive signed asymptotics for the field and its spatial derivatives at arbitrary fixed depth. The family determines the harmonic coefficients, the realization their spatial profiles. Even at identical depth and width, two realizations of the same sinusoidal field can approach it at different rates. We establish a general principle of exact perturbation transfer. For any reference activation preserved by an affine substitution with linear part $P$, a single equivalent realization at unchanged depth makes every additive perturbation $\psi$ act exactly as $P[\psi]$ in the original network. For Euler splines, a prescribed scalar convergence bound requires exact cancellation of an entire space of perturbations. We establish the minimum width required among sine-preserving affine substitutions fixed across degrees. Unit-fundamental and unit-peak normalization differ only by a scalar gain at fixed degree, yet yield linear and quadratic minimum-width growth, respectively, in the prescribed convergence base. We investigate directly trained cubic networks in signal reconstruction, differential equations and implicit geometry. The same harmonic construction permits arbitrary approximation accuracy through increasing width at any fixed positive degree. At cubic degree, the field and its first two derivatives converge uniformly on compact domains at unchanged depth.

\emph{Keywords.} Implicit neural representations, Euler spline networks, sinusoidal representation networks (SIRENs), equivalent realizations, activation perturbations, harmonic cancellation, approximation theory.

\begin{figure*}[t]
\centering
\begin{subfigure}[t]{0.32000\linewidth}\vspace{0pt}
\centering
\includegraphics[width=\linewidth]{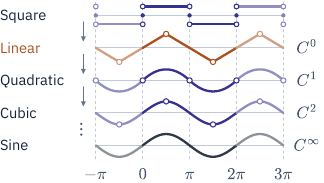}
\caption{Each periodic integration raises the degree by one. A quarter-period shift restores the phase of the fundamental. Open circles mark the knots. The cubic is the first member with two continuous derivatives.}\label{fig:integration}
\end{subfigure}\hfill%
\begin{subfigure}[t]{0.32000\linewidth}\vspace{0pt}
\centering
\includegraphics[width=\linewidth]{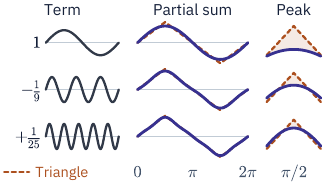}
\caption{Successive approximations to the triangle in \panelref{fig:integration}. Adding the third and fifth harmonics to the fundamental sharpens the peak of the partial sum (indigo) toward the exact corner (copper).}\label{fig:triangle}
\end{subfigure}\hfill%
\begin{subfigure}[t]{0.32000\linewidth}\vspace{0pt}
\centering
\includegraphics[width=\linewidth]{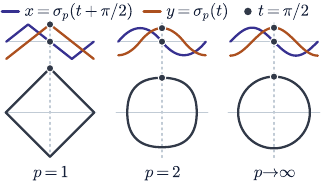}
\caption{Two neurons with fixed weights and biases trace a square at degree one, a rounded square at degree two and a circle in the limit. At the marked parameter $t=\pi/2$, the peak of the triangle in \panelref{fig:triangle} becomes the upper vertex of the square.}\label{fig:two-neurons}
\end{subfigure}
\caption{The Euler spline family.}\label{fig:family}
\end{figure*}

\section{Introduction}\label{sec:introduction}

A grayscale image, considered as a smooth function of two coordinates, admits three equivalent descriptions. We can prescribe its intensities, its gradient together with the intensity at one point, or its Laplacian together with the intensities along the boundary. Recovering the image from the third description amounts to solving a Poisson equation.

A piecewise-linear network can approximate the intensities arbitrarily closely, yet its Laplacian vanishes within every linear region. Sinusoidal representation networks (SIRENs) \citep{siren} can resolve fine detail in both a signal and its spatial derivatives, enabling reconstruction from gradients and the solution of Poisson and Helmholtz equations. In implicit geometry, the gradient and Hessian determine the normal and curvature of a regular level surface. Finding the surface along a viewing ray, however, generally requires solving a transcendental equation. For a piecewise-polynomial field, the intersection equation is polynomial on each piece.

We study Euler spline networks (\figref{fig:field}), implicit neural representations using the classical Euler splines \citep{deboor1976} as activations throughout their hidden layers. Starting from a square wave of unit fundamental amplitude, we take successive periodic integrals of zero mean, each shifted by a quarter period to restore the phase of the fundamental. Each integration raises the polynomial \mbox{degree} by one and divides the amplitude of harmonic $m$ by $m$. The corner of the triangle obtained by integrating a jump of the square wave (\figref{fig:integration}) can equally be reconstructed by superposing smooth harmonics (\figref{fig:triangle}).

In \figref{fig:two-neurons}, this corner becomes a vertex of a square traced by two neurons. With their weights and biases fixed, the same neurons trace a rounded square at degree two and a circle in the sinusoidal limit. Adding three sine neurons with phases $0,\pm2\pi/3$ to either coordinate leaves the circle unchanged. At every finite degree, however, their third harmonics add in phase.

We establish three structural results.

\begin{enumerate}
\def\labelenumi{(\roman{enumi})}
\item
  We unify networks with periodic triangular \citep{meronen2021}, quadratic \citep{quadinr} and higher-degree Euler spline activations within a single family whose limit at fixed affine parameters is the sinusoidal network. We derive a signed asymptotic expansion of the field and its spatial derivatives at arbitrary fixed depth. The third and fifth harmonics retain their scalar coefficients and acquire spatial profiles determined by the realization.
\item
  Two realizations of the same sinusoidal field agree in every spatial derivative, yet their responses to the same activation perturbation can differ. Even at identical depth and width, they can approach their common limit at different rates. We establish a general principle governing this freedom through the exact transfer of activation perturbations. For any reference activation preserved by an affine substitution with linear part $P$, a single transformation of the network parameters at unchanged depth realizes the transfer $\psi\mapsto P[\psi]$ for every additive perturbation $\psi$. In the Euler spline family, this freedom acts on the very overtones that determine the approximation error. By canceling successive overtones, we prescribe how a network approaches a function without changing the function it approaches.
\item
  We determine the exact minimum width required to achieve a scalar approximation error of $O(R^{-(p+1)})$ with a single sine-preserving affine substitution across degrees $p$. For each normalization and odd $R\geq3$, this asymptotic bound determines the kernel of $P$ on the span of the odd sine harmonics below $R$, imposing exact invariance under an entire space of perturbations. Unit-fundamental and unit-peak normalization differ only by an absorbable scalar gain at fixed degree. Across degrees, the two optimal constructions realize rank-one projections with identical images and equal nullities, yet their minimum widths grow linearly and quadratically in $R$, respectively.
\end{enumerate}

The cubic Euler spline is the first member of the family with continuous second derivatives. We investigate cubic networks as implicit representations in their own right through direct training on signals, differential equations and surfaces. Controlled substitution experiments test the quantitative predictions of the theory.

The construction developed to prescribe convergence in degree also permits arbitrary approximation accuracy at any fixed positive degree. Given a sinusoidal network, we obtain the parameters of its Euler spline approximations analytically, without retraining or access to the original data. At cubic degree, the field and its first two derivatives converge uniformly on compact domains at unchanged depth. We can thus choose the polynomial degree according to the required regularity and increase approximation accuracy independently through width.

\begin{figure*}[t]
\centering
\includegraphics[width=\linewidth]{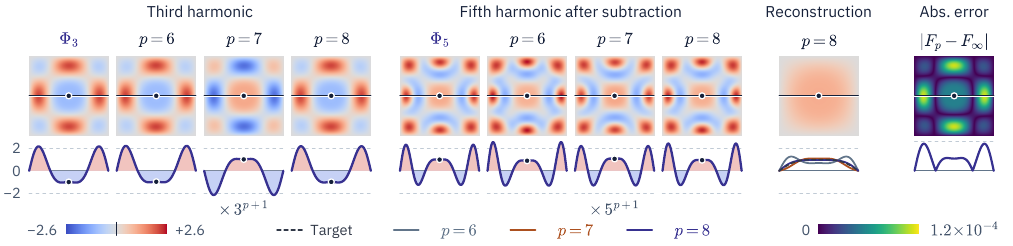}
\caption{Signed error at fixed weights. The leading error alternates in sign as the degree increases. Removing the third harmonic reveals the fifth at every degree shown. At right, the degree-8 reconstruction and its absolute error share the marked cut at $y=0$. Only the overlaid reconstruction curves exaggerate deviations from the target. The error map and its profile use the same fixed scale in both figures.}\label{fig:asymptotics}
\end{figure*}

\section{Related Work}\label{sec:related-work}

A spatial frequency that contributes little to the intensity of an image can contribute substantially to its Laplacian. Neural networks often learn the low frequencies of a signal first \citep{rahaman2019, xu2020}, a preference that depends on the activation function \citep{hong2022}. Fourier features introduce a tunable bandwidth at the input \citep{tancik2020}, while SIRENs employ sinusoidal activations throughout the hidden layers \citep{siren}. Gaussian activations localize a neuron's response \citep{ramasinghe2022}, and complex Gabor wavelets combine localization with oscillation \citep{wire2023, roddenberry2024}. Sampling theory provides a complementary account of signal reconstruction from translated activations, including sinc \citep{saratchandran2024}.

A sinusoidal activation contains a single harmonic. The rich spatial spectrum of a sinusoidal network arises through composition \citep{yuce2022, novello2022}. Analyses of kernel bandwidth \citep{belbuteperes2023}, frequency generation \citep{novello2025} and gradient propagation \citep{combette2026} have guided the initialization of these networks. FINER uses the bias to select regions of a variable-periodic activation with different local frequencies \citep{finer2024}, while HOSC controls the sharpness of the oscillations \citep{hosc2024}. SASNet learns spatial masks that localize the contributions of individual neurons \citep{sasnet2026}. Multiplicative combinations of filters \citep{mfn2021} allow explicit control over the frequency bands represented at successive scales \citep{bacon2022} and the decomposition of a field into independently manipulable subbands \citep{yang2022pnf}.

The harmonic content of the activation itself can be prescribed through infinite Fourier series \citep{molina2026} or learned through sinusoidal mixtures \citep{staf2026} and trainable Fourier coefficients \citep{fkan2025, shor2026}. Learnable activations have also been parameterized by Chebyshev polynomials \citep{sl2a2025}, adaptive linear splines \citep{unser2019, bohra2020} and piecewise Bernstein polynomials \citep{albool2026}, while tensor-product B-splines provide a first-layer basis \citep{grzenda2026}. In the Euler spline family, the polynomial degree determines both the regularity at the knots and the decay of the harmonics in the activation argument. A single such harmonic can contribute to many spatial frequencies of the represented field. Its spatial profile depends on the entire network realization, as we establish in \statementref{Section}{sec:activation-to-network}. After rescaling, the first two continuous members of the Euler spline family are the periodic triangle wave \citep{meronen2021, hekal2026} and the quadratic activation of QuadINR \citep{quadinr}.

Normalized Euler splines converge to sinusoids with increasing degree \citep{deboor1976, dlmf, navas2011mobius}. Conversely, sinusoids admit infinite expansions in dilated Euler polynomial pieces and triangular waves \citep{navas2011mobius, schneider2023}. At the network level, activation substitution has been studied through approximation bounds \citep{zhang2024, hu2020, schwartz2026}. Neuron replication, affine symmetries and refinement identities provide transformations that preserve the represented function \citep{net2net, vlacic2020, lopez2024}. A change of basis can also preserve the network function by transforming weights and activations simultaneously \citep{armenta2021}.

An affine symmetry of an activation gives rise to equivalent network realizations. We establish the mathematical relationship between these realizations when the activation is subsequently perturbed. Even when the perturbation breaks the original symmetry, its transfer through the linear part of the substitution remains exact. In the Euler spline family, the perturbations have a known harmonic structure. Weighted phase shifts have long been used for harmonic cancellation \citep{mensink2005, ru2009}, and Chen et al. \citep{chen2026} recover activation functions from particular periodic perturbations through shifted evaluations. On odd harmonics, pairing opposite phases in the extraction formulas of Vasilchenkova and Danchenko \citep{vasilchenkova2020, vasilchenkova2021} recovers the individual filters of \statementref{Section}{sec:price}. We establish which perturbation directions must be eliminated simultaneously under each normalization and determine the exact minimum width among sine-preserving affine substitutions fixed across degrees.

The approximation of a function and its derivatives by piecewise polynomials has been studied in classical spline theory \citep{lyche2017} and in neural networks \citep{belomestny2023, shen2023}. At fixed degree, the spacing of the surviving harmonics in \statementref{Section}{sec:payoff} plays the role of the knot spacing in classical spline estimates. In geometry, restricting a trilinearly interpolated field to a ray reduces surface intersection to a cubic equation within each voxel \citep{marmitt2004, hansson2022, wu2025alphasurf}. Sharp and Jacobson \citep{sharp2022} develop geometric queries for general neural implicit surfaces through range analysis.

\begin{figure*}[t]
\centering
\includegraphics[width=\linewidth]{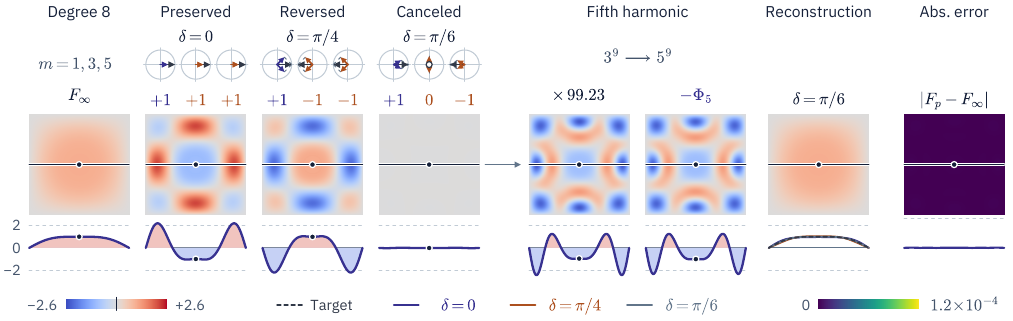}
\caption{Phase control at fixed degree, depth and width. The three phases preserve the sinusoidal target while keeping, reversing or canceling the third harmonic. Magnification by 99.23 reveals $-\Phi_5$. At right, the reconstruction at $\delta=\pi/6$ has 1.11\% of the sampled peak error of the degree-8 reconstruction in \figref{fig:asymptotics}. Only the overlaid curves exaggerate deviations from the target.}\label{fig:phase}
\end{figure*}

\section{The Family}\label{sec:family}

\subsection{From the square wave to the sine}\label{sec:integration}

We normalize the square wave once, giving its fundamental amplitude one,
\[
\begin{aligned}
\sigma_0(z)&=\frac{\pi}{4}\operatorname{sgn}(\sin z)
\\[3pt]&=\sin z+\frac{1}{3}\sin(3z)+\frac{1}{5}\sin(5z)+\cdots.
\end{aligned}
\]

The zero-mean periodic integral of $\sin z$ is $-\cos z$. A quarter-period shift to the left restores $\sin z$ exactly. We apply this operation repeatedly to $\sigma_0$ and denote the resulting Euler spline after $p$ integrations by $\sigma_p$ \citep{deboor1976}. Each integration raises the polynomial degree by one and divides the amplitude of harmonic $m$ by $m$. For each positive odd $m$ the two progressions are
\[
\setlength{\arraycolsep}{1.35pt}
\begin{array}{ccccccccc}
\text{\small square}&&\text{\small triangle}&&\text{\small quadratic}&&\text{\small cubic}&&\text{\small degree }p\\[4pt]
\sigma_0&\to&\sigma_1&\to&\sigma_2&\to&\sigma_3&\cdots&\sigma_p\\[6pt]
\dfrac1m&\to&\dfrac1{m^2}&\to&\dfrac1{m^3}&\to&\dfrac1{m^4}&\cdots&\dfrac1{m^{p+1}}.
\end{array}
\]

The two levels of the square wave become the two slopes of the triangle in \figref{fig:integration}. Each jump becomes a corner. With each further integration the discontinuity moves one derivative higher, so the pieces of $\sigma_p$ join with $C^{p-1}$ regularity for $p\ge1$.

The same corner emerges from a sum of smooth waves in \figref{fig:triangle}. The phase shift that restores the fundamental reverses the third harmonic and preserves the fifth. The first two corrections to sine are therefore $-\frac{1}{9}\sin(3z)$ and $+\frac{1}{25}\sin(5z)$. Both raise the peak at $z=\frac{\pi}{2}$. Every finite partial sum has a horizontal tangent there, yet the limiting wave has a corner. In the curve $t\mapsto(\sigma_p(t+\frac{\pi}{2}),\sigma_p(t))$ this corner becomes a vertex of the square in \figref{fig:two-neurons}.

In the Fourier reconstruction we hold the degree fixed and add overtones. In the integration sequence we retain the entire series and raise the degree. Only the fundamental keeps its amplitude. Of the overtones, the third starts with the largest amplitude and decays most slowly. The first correction that sharpens the triangle thus becomes the leading term in its family's approach to sine.

\subsection{From an activation to a network}\label{sec:activation-to-network}

Let $F[\varphi]$ be a fully connected network with activation $\varphi$ throughout its hidden layers and a scalar affine readout. Fix its architecture, weights and biases and write
\[
F_p=F[\sigma_p],\qquad F_\infty=F[\sin].
\]

With $L$ hidden layers, $F_p$ is $C^{p-1}$ and piecewise polynomial of degree at most $p^L$, independently of the width (\statementref{Appendix}{app:scalar}).

Every hidden neuron receives the same third-harmonic coefficient, yet evaluates the wave at its own preactivation. Varying that coefficient simultaneously in all hidden layers gives the spatial profile
\[
\Phi_3(x)=\left.\frac{d}{d\epsilon}
F[\sin+\epsilon\sin(3\,\cdot)](x)\right|_{\epsilon=0}.
\]

The harmonic index refers to the activation argument. Each neuron contributes $\sin(3z)$ at its preactivation $z$, weighted by the sensitivity of the output to its activation value. Replacing $\sin(3z)$ by $\sin(5z)$ in the same sum gives $\Phi_5$. One forward and one reverse pass through the sine network supply the preactivations and sensitivities for both profiles.

The first variation is linear. The largest possible quadratic interaction carries two factors of $3^{-(p+1)}$ and thus decays as $9^{-(p+1)}$, faster even than the seventh harmonic. The first two scalar coefficients pass through the network unchanged.

\begin{theorem}[Signed network asymptotics]
\label{thm:signed-asymptotics}

For any fixed finite hidden depth $L\ge1$, positive finite widths and affine parameters independent of $p$, the scalar and network errors satisfy
\[
\begin{aligned}
\sigma_p(z)-\sin z
&=\frac{(-1)^p}{3^{p+1}}\sin(3z)
\\[2pt]&\quad{}+\frac{1}{5^{p+1}}\sin(5z)
+O\left(\frac{1}{7^{p+1}}\right),\\[8pt]
F_p(x)-F_\infty(x)
&=\frac{(-1)^p}{3^{p+1}}\Phi_3(x)
\\[2pt]&\quad{}+\frac{1}{5^{p+1}}\Phi_5(x)
+O\left(\frac{1}{7^{p+1}}\right).
\end{aligned}
\]

For every fixed integer $r\ge0$ and $p>r$, the estimates hold in $C^r(\mathbb R)$ and $C^r(\Omega)$, respectively, on any compact box $\Omega$ with nonempty interior. The network estimate is uniform over compact parameter sets at fixed architecture (\statementref{Appendix}{app:propagation}).

\end{theorem}

In \figref{fig:asymptotics} the pattern of $\Phi_3$ reverses sign twice over degrees six through eight. Subtracting its signed contribution reveals $\Phi_5$ with the same sign at all three degrees. \statementref{Appendix}{app:signed-predictions} examines these predictions through second order in trained networks.

\begin{corollary}[Sharpness and cancellation]
\label{cor:sharpness}

Under the assumptions of \statementref{Theorem}{thm:signed-asymptotics},
\[
\lVert F_p-F_\infty\rVert_{C^r(\Omega)}
=\Theta\left(\frac{1}{3^{p+1}}\right)
\quad\Longleftrightarrow\quad \Phi_3\not\equiv0.
\]

This holds on an open dense set of full Lebesgue measure in the unrestricted affine parameter space. If $\Phi_3\equiv0$ and $\Phi_5\not\equiv0$, the order is $\Theta(5^{-(p+1)})$. If both vanish, the error is $O(7^{-(p+1)})$.

\end{corollary}

At $\epsilon=0$ the perturbed network represents the sinusoidal field. Its derivative there is the leading error profile. Two realizations of the same field agree in value and can differ in this derivative.

\section{The Freedom}\label{sec:freedom}

\subsection{One function, different realizations}\label{sec:equivalent-realizations}

We now fix the sinusoidal field and vary its realization. Three sine neurons spaced a third of a period apart sum to zero. Their third harmonics are a full period apart and add in phase. With $s_m(z)=\sin(mz)$, the perturbation of \statementref{Section}{sec:family} gives
\[
\sum_{j=-1}^{1}(s_1+\epsilon s_3)
\left(z+\frac{2\pi j}{3}\right)=3\epsilon s_3(z).
\]

At $\epsilon=0$ these neurons contribute nothing to the field. Their contribution to its first variation is three times the third harmonic.

Two neurons suffice to vary the leading error continuously while representing sine itself. For $\cos\delta\ne0$, consider the symmetric pair
\[
S_\delta[f](z)=\frac{f(z+\delta)+f(z-\delta)}{2\cos\delta}.
\]

A shift of $\delta$ advances the phase of harmonic $m$ by $m\delta$. The addition formula gives $S_\delta[s_m]=\frac{\cos(m\delta)}{\cos\delta}s_m$. In particular,
\[
S_\delta[s_1+\epsilon s_3]
=s_1+\epsilon(1-4\sin^2\delta)s_3.
\]

Replacing every neuron by this pair preserves the sinusoidal field and multiplies $\Phi_3$ by $1-4\sin^2\delta$. At $\delta=\frac{\pi}{4}$ the third harmonic reverses sign. At $\delta=\frac{\pi}{6}$ its two copies are half a period apart. The pair then returns $s_1$ exactly for every $\epsilon$. Cancellation takes place inside each activation, eliminating all subsequent nonlinear interactions involving the third harmonic.

Both phases reverse the fifth harmonic. After substitution the two realizations therefore have the same depth, width and sinusoidal limit, yet on any compact interval of positive length their errors have different orders,
\[
\begin{aligned}
S_{\frac{\pi}{4}}[\sigma_p]-\sin
&=\frac{(-1)^{p+1}}{3^{p+1}}s_3+O(5^{-(p+1)}),\\
S_{\frac{\pi}{6}}[\sigma_p]-\sin
&=-\frac{1}{5^{p+1}}s_5+O(7^{-(p+1)}).
\end{aligned}
\]

In \figref{fig:asymptotics} we exposed $\Phi_5$ by subtracting a prediction from the output error. In \figref{fig:phase} we change the realization of the same sinusoidal field. The fifth profile becomes the leading error, with reversed sign.

\subsection{Exact transfer of activation perturbations}\label{sec:perturbation-transfer}

For the symmetric pair, the change in the leading error profile follows by differentiating an identity that holds for every perturbation amplitude. The underlying identity extends to arbitrary perturbations of a reference activation preserved by an affine substitution.

Consider an affine substitution consisting of $w$ copies of an activation~$f$,
\[
U[f]=c+P[f],\qquad
P[f](z)=\sum_{j=1}^{w}\gamma_j f(a_jz+b_j),
\]
with real offset $c=U[0]$, slopes $a_j$, phases $b_j$ and weights $\gamma_j$. We call the linear part $P$ the perturbation transfer operator.

\begin{proposition}[Exact transfer of activation perturbations]
\label{prop:activation-transfer}

Let $F$ be a network as in \statementref{Section}{sec:activation-to-network} and let $U$ preserve a reference activation $\rho$, so that $U[\rho]=\rho$. A single transformation of the affine parameters, with $w$ copies of each hidden neuron and unchanged depth, gives a realization $\widetilde F$ satisfying
\[
\widetilde F[f]=F[U[f]]
\]
for every scalar activation $f$. In particular, $\widetilde F[\rho]=F[\rho]$, and for every finite-valued perturbation $\psi:\mathbb R\to\mathbb R$ we obtain the transfer identity
\[
\widetilde F[\rho+\psi]=F[\rho+P[\psi]].
\]

The transformation is independent of the perturbation. The identity holds at arbitrary perturbation magnitude and requires no periodicity or regularity of either function (\statementref{Appendix}{app:spectral-control}).

\end{proposition}

The action on the perturbation is linear, even though its subsequent propagation through the network is nonlinear. Since $U[f+\eta]=U[f]+P[\eta]$, every perturbation in the kernel of $P$ disappears exactly,
\[
\widetilde F[f+\eta]=\widetilde F[f]
\qquad\text{whenever }P[\eta]=0.
\]

This holds for every $f$, eliminating all nonlinear interactions involving $\eta$ even in the presence of other perturbations.

For ReLU, positive homogeneity gives a two-neuron substitution $U[f](z)=2f(z)-\frac12 f(2z)$ that preserves the activation and eliminates every perturbation of the form $\psi(z)=\epsilon z^2$ exactly.

For example, the substitution $U[f](z)=\frac{f(z)-f(-z)}{2}$ preserves every odd activation, including $\tanh$, and eliminates every even perturbation. Every Euler spline is odd, so this two-neuron substitution leaves the entire Euler spline sequence unchanged, whereas the equally wide symmetric pair at $\delta=\pi/6$ eliminates the third harmonic and raises the guaranteed scalar convergence base from three to five under fundamental normalization.

The transfer identity also determines the first variation. Denote the pointwise first variations of the original and transformed realizations at $\rho$ by $\Phi_\rho$ and $\widetilde\Phi_\rho$, respectively. The corresponding difference quotients agree at every nonzero step. Consequently, whenever either derivative exists, both exist and
\[
\widetilde\Phi_\rho[\phi]=\Phi_\rho[P[\phi]].
\]

For $\rho=\sin$, continuity of the direction $\phi$ suffices (\statementref{Appendix}{app:profiles}). In the notation of \statementref{Section}{sec:family}, $\Phi=\Phi_{\sin}$ and $\Phi_m=\Phi_{\sin}[s_m]$. Thus $\widetilde\Phi_m=\Phi_{\sin}[P[s_m]]$, which for $m=3$ recovers the phase dependence in \statementref{Section}{sec:equivalent-realizations}.

\subsection{Prescribing convergence}\label{sec:prescribing-convergence}

Fix a sine-preserving affine substitution $U=c+P$ throughout the Euler spline family. Under fundamental normalization, the transfer identity gives
\[
\begin{aligned}
U[\sigma_p]-\sin
&=P[\sigma_p-\sin]\\[4pt]
&=\sum_{\substack{m\ge3\\m\ \mathrm{odd}}}
\frac{\chi(m)^p}{m^n}P[s_m],
\end{aligned}
\]
where $n=p+1$ and $\chi(m)=\sin(m\pi/2)$.

The Euler spline determines the coefficient of each harmonic. The realization determines its response. Keeping the same realization throughout the degree sequence makes each response independent of $p$. Since successive overtones decay at distinct rates, the first nonzero response determines the order of the scalar error.

For any odd $R\ge3$ and interval $I$ of positive length, we therefore obtain the cancellation criterion (\statementref{Appendix}{app:separation}),
\[
\begin{gathered}
\begin{gathered}
\|U[\sigma_p]-\sin\|_{C^0(I)}=O(R^{-n})\\[4pt]
\Updownarrow\\[4pt]
P[s_m]=0,\qquad 3\le m<R,\quad m\text{ odd}.
\end{gathered}
\end{gathered}
\]

A particular network can exhibit further cancellations through vanishing spatial profiles, as in \statementref{Corollary}{cor:sharpness}.

For $R=7$, we must eliminate the third and fifth harmonics simultaneously. The symmetric pair at $\delta=\frac{\pi}{4}$ reverses both while preserving the fundamental and the seventh harmonic. Averaging its output with that of an unshifted neuron therefore achieves base seven with three copies.

We select the fundamental by weighting shifts $b$ proportionally to $\cos b$. The identity
\[
2\cos b\cos(mb)
=\cos((m-1)b)+\cos((m+1)b)
\]
shows that only the fundamental produces a constant term. Equally spaced phases average out all even frequencies from $2$ through $R-1$. One endpoint has zero weight, leaving $w=(R-1)/2$ copies,
\[
\begin{aligned}
U_R[f](z)&=\frac{2}{w+1}\sum_{j=1}^w\cos b_j\,f(z+b_j),
\\[2pt] b_j&=-\frac{\pi}{2}+\frac{j\pi}{w+1}.
\end{aligned}
\]

\begin{theorem}[Spectral control through equivalent realizations]
\label{thm:spectral-control}

Under the assumptions of \statementref{Theorem}{thm:signed-asymptotics}, replacing each neuron by $U_R$ preserves depth and the represented sinusoidal field for every odd $R\ge3$. The transformed affine parameters are independent of $p$. With $\chi(R)=\sin(R\pi/2)$ and $\Phi_R$ the first variation along $s_R$,
\[
F[U_R[\sigma_p]]-F_\infty
=-\frac{1}{R^n}\chi(R)^n\Phi_R
+O\left(\frac{1}{(R+2)^n}\right).
\]

The estimate holds in $C^r(\Omega)$ with the uniformity of \statementref{Theorem}{thm:signed-asymptotics}. The rate is sharp when $\Phi_R\not\equiv0$, as holds for almost every unrestricted base parameter vector. \statementref{Appendix}{app:spectral-control} gives the scalar expansion and proof. \statementref{Appendix}{app:attainment} reports the equal-width comparison.

\end{theorem}

We can prescribe how the network approaches a function without changing the function it approaches.

The cancellation criterion has a further consequence. In the Euler spline sequence, the overtones occur with prescribed amplitudes that decrease with degree. Yet a substitution that achieves the prescribed scalar rate must eliminate each of the corresponding perturbation directions independently. Their coefficients can subsequently take arbitrary values without affecting the transformed network.

An asymptotic bound on the scalar approximation error along a single Euler spline sequence thus imposes an exact invariance under an entire space of perturbations.

\begin{figure*}[t]
\begin{minipage}[t]{\columnwidth}\vspace{0pt}\captionsetup{type=figure}
\centering
\includegraphics[width=\linewidth]{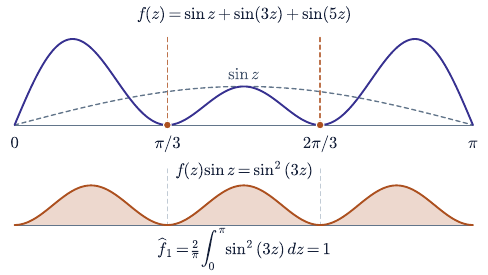}
\caption{The two sampling points of the canceling pair in \figref{fig:phase} are zeros of this wave. Yet the shaded area gives a first sine coefficient of one. These samples cannot distinguish the wave from zero.}\label{fig:invisible}
\end{minipage}\hfill%
\begin{minipage}[t]{\columnwidth}\vspace{0pt}\captionsetup{type=figure}
\centering
\includegraphics[width=\linewidth]{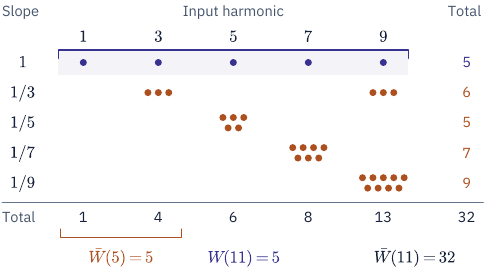}
\caption{Each dot counts one neuron. Five copies reach base 11 under fundamental normalization (indigo row) and base 5 under peak normalization (first two columns). Reaching base 11 under peak normalization requires all 32 copies.}\label{fig:width}
\end{minipage}
\end{figure*}

\section{The Price}\label{sec:price}

\subsection{The minimum number of copies}\label{sec:minimum-copies}

For $R=2q+3$, the centered phase grid realizes this invariance under $q$ independent perturbation directions using $q+1$ copies of each neuron. All copies have unit slope. We now determine the minimum width when the slopes, phases and weights can be chosen independently.

A copy of slope $a$ sends harmonic $m$ to frequency $m|a|$. Since the sine harmonics are odd, we can replace a negative slope by its opposite and negate both the phase and the weight. For each fixed input harmonic, distinct positive slopes give linearly independent frequencies on every interval of positive length. Only the unit-slope group can reproduce the fundamental from sine. The same group must cancel each prescribed overtone on its own.

These identities hold under translation and hence for every phase of each harmonic. On a wave $f$ composed of the odd frequencies below $R$, the unit-slope group retains precisely the fundamental. If this group contains $k$ copies, evaluating their sum at $\frac{\pi}{2}$ gives the first sine coefficient of~$f$,
\[
\sum_{j=1}^k\gamma_j f\left(\frac{\pi}{2}+b_j\right)=\widehat f_1.
\]

The canceling pair of \figref{fig:phase} samples the wave at $\frac{\pi}{3}$ and $\frac{2\pi}{3}$. Both are zeros of $f=s_1+s_3+s_5$, although its fundamental coefficient is one (\figref{fig:invisible}). The pair that eliminates the third harmonic cannot also eliminate the fifth.

For arbitrary sampling positions, a wave invisible to all $k$ copies is
\[
f(z)=\sin z\prod_{j=1}^k\cos^2(z-b_j).
\]

Each factor introduces the prescribed zero, preserves odd frequencies and raises the highest frequency by two. Since $f(z)\sin z$ is nonnegative and positive on an open interval, $\widehat f_1>0$. If $k\le q$, all frequencies lie below $R=2q+3$, yet every sample is zero. Hence $k\ge q+1$, exactly the number used in \statementref{Section}{sec:freedom}.

\begin{theorem}[Minimum width under fundamental normalization]
\label{thm:fundamental-width}

For odd $R\ge3$, the minimum number of real affine copies of $\sigma_p$ in a substitution that preserves sine exactly and achieves scalar error $O(R^{-n})$ on an interval of positive length, with all parameters independent of $p$, is
\[
W(R)=\frac{R-1}{2}.
\]

The minimum is the same in every fixed $C^r$ norm. Each additional overtone costs exactly one additional neuron.

\end{theorem}

\subsection{One scalar factor}\label{sec:normalization}

We normalized the fundamental once in \statementref{Section}{sec:family}. The peak receives a contribution from every overtone, as we saw at the corner of the triangle in \figref{fig:triangle}. Classical unit-peak normalization \citep{deboor1976} divides the same spline by its height $D_p$,
\[
\bar\sigma_p=\frac{\sigma_p}{D_p},\qquad
D_p=\sigma_p\left(\frac{\pi}{2}\right)
=1+\frac{(-1)^n}{3^n}+\frac{1}{5^n}+\cdots .
\]

At any fixed degree the outgoing weights absorb this gain. Across degrees the gain varies. Each overtone now carries a correction to the fundamental,
\[
\medmuskip=3.5mu
\begin{aligned}
D_p(\bar\sigma_p-\sin)
&=(\sigma_p-\sin)-(D_p-1)\sin\\
&=\frac{(-1)^p}{3^n}(s_3+s_1)+\frac{1}{5^n}(s_5-s_1)+\cdots .
\end{aligned}
\]

The third harmonic takes the value $-1$ at the peak. Its correction survives the cancellation of \statementref{Section}{sec:freedom},
\[
S_{\frac{\pi}{6}}[s_3]=0,\qquad
S_{\frac{\pi}{6}}[s_3+s_1]=s_1 .
\]

The three neurons that opened \statementref{Section}{sec:freedom} supply exactly the missing correction. At slope $\frac13$ they still sum to zero on sine, while the third harmonic in each becomes the fundamental. Subtracting their mean from the pair eliminates the whole leading error. Recovering base five now takes five neurons. \statementref{Appendix}{app:width-laws} gives the signed construction.

\subsection{Two projections and their exact price}\label{sec:projections}

The transfer identity applies to both normalizations. For every odd $3\le m<R$, the corresponding cancellation conditions are
\[
\begin{aligned}
P[s_m]&=0 &&\text{(unit fundamental)},\\[6pt]
P[s_m-\chi(m)s_1]&=0 &&\text{(unit peak)}.
\end{aligned}
\]

The first set of perturbations leaves the fundamental coefficient unchanged. The second leaves the value at $\frac{\pi}{2}$ unchanged.

Consider the space of odd sine harmonics below $R$, $V_R=\operatorname{span}\{s_1,s_3,\ldots,s_{R-2}\}$. The two explicit zero-offset constructions realize two projections onto the same line,
\[
\Pi[f]=\widehat f_1\sin,\qquad
\bar\Pi[f]=f\left(\frac{\pi}{2}\right)\sin.
\]

Both projections have rank one, the same image and the same nullity $\frac{R-3}{2}$. The two sets of perturbation directions form bases of their respective kernels.

Write $(\tau_p,\Pi_*)$ for either $(\sigma_p,\Pi)$ or $(\bar\sigma_p,\bar\Pi)$. For any sine-preserving affine substitution $U=c+P$ fixed across degrees, the cancellation criterion on an interval $I$ of positive length takes a common form,
\[
\begin{gathered}
\|U[\tau_p]-\sin\|_{C^0(I)}=O(R^{-n})
\\[4pt]\Longleftrightarrow\quad
\ker(P|_{V_R})=\ker\Pi_*.
\end{gathered}
\]

Indeed, cancellation requires the kernel of $P$ to contain the prescribed perturbation space. Since $P[s_1]=s_1-c\ne0$ and that space has codimension one in $V_R$, equality follows (\statementref{Appendix}{app:reciprocal-slopes}).

The prescribed convergence bound completely determines the kernel of the transfer operator on $V_R$. By the transfer identity, every perturbation in this kernel leaves the transformed network unchanged at arbitrary magnitude.

The first projection extracts a single harmonic. The second collects a contribution from every harmonic and reproduces their sum, with the appropriate signs, as a sine wave.

To produce frequency one from harmonic $d$ requires slope $\frac1d$. The same independence of frequencies that made additional slopes unnecessary in \statementref{Theorem}{thm:fundamental-width} now makes them indispensable. Every odd $d<R$ needs its own group of neurons to recover its coefficient and suppress the other harmonics.

Let $h_d$ count the odd multiples of $d$ below $R$. \statementref{Appendix}{app:width-laws} extends the invisible-wave argument to show that each group needs at least $dh_d$ samples and constructs centered grids attaining all these bounds simultaneously. Each additional odd harmonic $m$ therefore costs $d$ copies in every group with $d\mid m$. The ninth harmonic is the first with an intermediate divisor. It costs $1+3+9=13$ additional neurons (\figref{fig:width}).

\begin{theorem}[Minimum width under unit-peak normalization]
\label{thm:peak-width}

Under the conditions of \statementref{Theorem}{thm:fundamental-width}, the minimum number of copies of $\bar\sigma_p$ is
\[
\bar W(R)=\sum_{\substack{1\le d<R\\d\ \mathrm{odd}}}dh_d
=\sum_{\substack{1\le m<R\\m\ \mathrm{odd}}}\sum_{d\mid m}d
\sim\frac{\pi^2}{32}R^2 .
\]

Every minimum-width substitution has scalar error $\Theta(R^{-n})$ in each fixed $C^r$ norm. \statementref{Appendix}{app:attainment} reports the measured bases for both constructions.

\end{theorem}

The asymptotic constant admits a simple interpretation within the family itself. The sum of the squared harmonic amplitudes of the original square wave is precisely the height of its first integral at the peak. Consequently,
\[
\bar W(R)\sim D_1\,W(R)^2,
\qquad D_1=\sigma_1\left(\frac{\pi}{2}\right)
=\frac{\pi^2}{8}.
\]

The normalization factor of the triangle reappears in the asymptotic relation between the two minimum widths.

The two projections eliminate equally many independent perturbation directions. The minimum width required to realize them grows linearly for one and quadratically for the other. The difference arises from the structure of the perturbations that a single realization must eliminate throughout the degree sequence.

At fixed degree, however, the same scalar gain applies at every width.

\section{The Payoff}\label{sec:payoff}

\subsection{Cubic Euler spline networks as implicit representations}\label{sec:cubic-representations}

The three descriptions of an image in \statementref{Section}{sec:introduction} involve its values, its gradient and its Laplacian. The cubic is the first member of the family that guarantees continuity of all three across the boundaries of its polynomial pieces at every network depth. We choose the cubic on these grounds and train it directly.

For each task we fit a unit-fundamental cubic network and an equally sized SIREN to the same signal. They share the initial affine parameters, samples, supervision and optimization settings. Each learns its own weights. The independently trained SIREN provides the empirical benchmark. Replacing the activations of the trained cubic network by sine while retaining its weights gives its mathematical limit. \statementref{Section}{sec:regimes} uses both sinusoidal fields.

\begin{table}[bp]
\centering
\caption{Direct training at equal network size.}\label{tab:direct-training}
{\small\renewcommand{\arraystretch}{1.3}%
\resizebox{\ifdim\width>\linewidth\linewidth\else\width\fi}{!}{%
\begin{tabular}{lllrr}
\toprule
Experiment & Task & Measure & SIREN & Cubic Euler \\
\midrule
E1a & Analytical field & Field RMSE $\downarrow$ & 0.002420 & 0.001695 \\
E1b & Cameraman & PSNR (dB) $\uparrow$ & 35.098 & 35.945 \\
E2a & Gradient supervision & Field RMSE $\downarrow$ & 0.003486 & 0.003322 \\
E2b & Poisson equation & Field RMSE $\downarrow$ & 0.019174 & 0.018990 \\
E2c & Helmholtz equation & Field RMSE $\downarrow$ & 0.019982 & 0.021267 \\
E3 $\cdot$ F02 & FanDisk & Surface F1 $\uparrow$ & 0.968531 & 0.968691 \\
\bottomrule
\end{tabular}}}
\end{table}

E1 and E2 report means over three paired seeds with four hidden layers of width 256 and 2,000 updates. E3 uses five hidden layers of width 256 and 10,000 updates on one paired seed.

We trained both networks on the same analytical field using each of the three descriptions in turn. For both activations the mean value error was lowest with value supervision, the gradient error with gradient supervision and the Laplacian error with Poisson supervision (\statementref{Table}{tab:field}). The Helmholtz equation couples the field to its Laplacian. In all three pairs the cubic achieved smaller equation and boundary residuals, while the SIREN recovered the field and its gradient more accurately.

The cubic achieved higher PSNR and SSIM in all three Cameraman fits. With curvature supervision, both FanDisk reconstructions had one closed component of Euler characteristic two. Their F1 difference fell within the variation of repeated mesh evaluations, and the SIREN had lower Chamfer distances. Across these tasks the two representations attained comparable reconstruction accuracy.

\subsection{Accuracy at fixed degree}\label{sec:fixed-degree}

We introduced width to control convergence as the degree increases. We now hold the degree fixed. The same calculation that identified the first surviving overtone in \statementref{Section}{sec:freedom} identifies all the others. The grid retains harmonic $m$ whenever $m-1$ or $m+1$ is a multiple of $2(w+1)$. The surviving overtones occur in pairs,
\[
m=2k(w+1)\pm1,\qquad k=1,2,\ldots,
\]
each with its original amplitude. The ratio of the two amplitudes in the first pair explains the difference between the two limits,
\[
\left(\frac{2w+1}{2w+3}\right)^{p+1}
\longrightarrow
\begin{cases}
0,&w\text{ fixed},\quad p\to\infty,\\
1,&p\text{ fixed},\quad w\to\infty.
\end{cases}
\]

At fixed width the first surviving harmonic dominates the scalar error. At fixed degree both members of the pair become comparable. Increasing width moves the first pair to higher frequencies and spreads successive pairs farther apart. Each differentiation of the harmonic contributes a factor of $m$. Summing the resulting amplitudes $m^{-(p+1-r)}$ over the surviving pairs gives one more power of decay in $w$ than summing over the entire odd tail.

\begin{corollary}[Approximation at fixed degree]
\label{cor:fixed-degree}

Fix a sinusoidal network $F_\infty$ of finite depth, a compact box $\Omega$ and an integer $p\ge1$. With $w$ copies of each hidden neuron at unchanged depth,
\[
\begin{gathered}
\left\|F[U_{2w+1}[\sigma_p]]-F_\infty\right\|_{C^r(\Omega)}
=O\left(\frac{1}{(w+1)^{p+1-r}}\right),\\[2pt]
0\le r<p .
\end{gathered}
\]

\end{corollary}

Together, \statementref{Theorem}{thm:spectral-control} and \statementref{Corollary}{cor:fixed-degree} give two readings of one construction,
\[
\begin{array}{c|c|c}
\text{Fixed}&\text{Increasing}&\text{Error in }C^r(\Omega)\\[3pt]
\hline
\rule{0pt}{12pt}
w&p&O\left((2w+1)^{-(p+1)}\right)\\[3pt]
p&w&O\left((w+1)^{r-p-1}\right).
\end{array}
\]

Degree determines how rapidly the overtones decay. Width determines which of them survive. At cubic degree we obtain
\[
\begin{array}{c|ccc}
 & C^0&C^1&C^2\\[3pt]
\hline
\rule{0pt}{12pt}
\text{Error}&O(w^{-4})&O(w^{-3})&O(w^{-2}).
\end{array}
\]

These are constructive upper bounds (\statementref{Appendix}{app:fixed-degree}). The exact minima of \statementref{Section}{sec:price} concern the prescribed rate as the degree increases.

\subsection{Retaining polynomial structure}\label{sec:polynomial-structure}

Each neuron in a single hidden layer receives an affine function of the ray parameter. Its knot crossings partition a compact ray segment into intervals. On the common partition, the affine readout combines polynomial pieces without raising their degree.

\begin{proposition}[Polynomial restriction to a line]
\label{prop:polynomial-restriction}

A degree-$p$ Euler spline network with one hidden layer restricts to a piecewise polynomial of degree at most $p$ along every line, independently of width. At cubic degree, the intersection of its graph with a ray of position $x(\eta)$ and height $a(\eta)$ satisfies on each interval
\[
a(\eta)-F(x(\eta))=c_0+c_1\eta+c_2\eta^2+c_3\eta^3=0.
\]

\end{proposition}

\begin{figure}[!tbp]
\centering
\includegraphics[width=\linewidth]{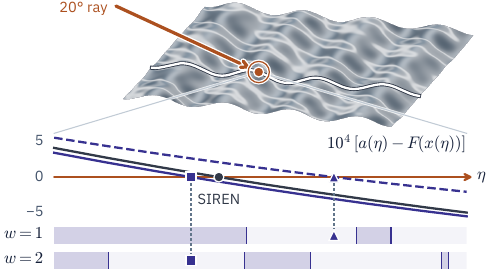}
\caption{The white curve marks a section of the SIREN relief. The enlarged detail shows the first intersections of the same $20^\circ$ ray with the reference surface and its two cubic realizations as zeros of $a(\eta)-F(x(\eta))$. The aligned strips show four polynomial intervals for $w=1$ and six for $w=2$. On each interval the intersection equation has degree at most three.}\label{fig:ray}
\end{figure}

We obtain isolated roots by formula and retain those in the interval. If all coefficients vanish, the entire interval lies on the graph. Increasing width can refine the partition while leaving the degree bound unchanged (\figref{fig:ray}).

All 294,912 converted ray records were resolved. In 1,152 independent checks, the roots agreed with direct evaluation of the cubic field to within $4.82\times10^{-13}$ in ray parameter. Agreement with the sinusoidal surface also depends on the viewing direction. At $5^\circ$, increasing the width from one to two copies reduced the number of rays with a different intersection count from 618 to 79 out of 49,152. \statementref{Appendix}{app:cubic-width} distinguishes the motion of a crossing from a change in first visibility.

\subsection{Two readings of the same construction}\label{sec:regimes}

We return to the three pairs trained on the analytical field in E1a. Each member of a pair supplies a different experiment. All learned parameters remain fixed.

\emph{Increasing degree at fixed width (E6).} We take the sinusoidal limit of each trained cubic network. The phases $\frac{\pi}{4}$ and $\frac{\pi}{6}$ give two realizations of this field at the same depth and width. Over degrees 8 through 12, the fitted convergence bases span 2.996--3.003 and 4.974--5.020, respectively, across the three seeds and derivative orders zero through two (\statementref{Appendix}{app:attainment}).

\emph{Increasing width at fixed degree (E8).} We analytically convert each independently trained SIREN into a cubic Euler spline approximation with $w=1,2,4,8,16,32$ copies per neuron, without retraining. The affine transformation preserves the sinusoidal field exactly before cubic substitution. Fitting the sampled maximum errors against $w+1$ on logarithmic axes over the three largest widths gives mean decay orders of 4.046, 3.058 and 1.985 in $C^0$, $C^1$ and $C^2$, respectively (\statementref{Appendix}{app:cubic-width}).

\begin{figure}[!tbp]
\centering
\includegraphics[width=\linewidth]{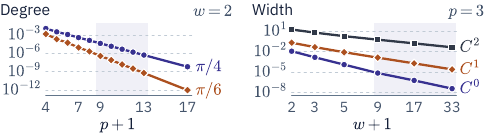}
\caption{Two readings of the same construction. At fixed width, the field error decays geometrically with degree for the two phases $\delta=\pi/4,\pi/6$ (left). At fixed cubic degree, increasing width reduces the errors through derivative orders zero, one and two (right). Points show arithmetic means of sampled maximum errors over three seeds. Shading marks the fitting windows $p=8,\ldots,12$ and $w=8,16,32$.}\label{fig:regimes}
\end{figure}

We began with three descriptions of the same image. For an image represented by a sinusoidal network, we can approximate its intensities, its gradient and its Laplacian simultaneously to arbitrary accuracy within a single cubic representation. The polynomial degree remains three throughout.

\section{Discussion}\label{sec:discussion}

The two neurons in the \hyperref[sec:introduction]{introduction} represent a square exactly at degree one. The overtones that give the square its corners account for its entire departure from the limiting circle. The third harmonic that sharpens the peak of the triangle in \figref{fig:triangle} is the first harmonic we eliminate in \figref{fig:phase}. Its significance depends on the function we wish to represent.

The experiments illustrate this distinction. \statementref{Corollary}{cor:fixed-degree} establishes that a cubic Euler spline network can approximate a given sinusoidal field and its first two derivatives to arbitrary accuracy on a compact box. In E8, the measured decay orders agree with the predicted orders of four, three and two. In E1a, the independently trained cubic networks already achieve a lower mean reconstruction error on the original signal than the SIRENs that serve as the targets of E8. The sinusoidal limit provides a mathematical reference for the entire family. The accuracy attainable through direct training depends on the signal and its supervision.

In \statementref{Section}{sec:perturbation-transfer} we establish a general principle of exact perturbation transfer. For any reference activation preserved by an affine substitution, a single equivalent realization at unchanged depth transfers every additive perturbation through the linear part of the substitution. We defer a systematic investigation of this principle across activation families to a separate study.

For Euler splines, the distinct decay rates of the overtones allow us to infer an exact invariance from a scalar convergence bound along a single degree sequence (\statementref{Section}{sec:projections}). The bound determines an entire space of perturbations to which the transformed network is insensitive at arbitrary magnitude.

At any fixed degree the outgoing weights absorb the scalar gain relating the two normalizations. Across degrees the gain varies because each overtone contributes to the peak at its own decay rate. The two optimal constructions realize rank-one projections with the same image and nullity, yet the minimum width grows linearly in the prescribed base under unit-fundamental normalization and quadratically under unit-peak normalization.

No increase in width can reconcile the two cancellation requirements. To reach scalar base five, the linear part $P$ of a fixed sine-preserving affine substitution must annihilate $s_3$ under unit-fundamental normalization and $s_3+s_1$ under unit-peak normalization. The respective minimum widths are two and five. The directions differ by the fundamental itself, and sine preservation gives $P[s_1]=s_1-c\ne0$. Thus any such substitution attaining scalar base five or higher under one normalization has scalar error $\Theta(3^{-(p+1)})$ under the other.

At fixed degree, the approximation orders $p+1-r$ for derivatives of order $r$ coincide with the classical orders of spline approximation \citep{lyche2017}. Here they arise from the spacing of the surviving harmonics in the same construction that attains the minimum width for a prescribed convergence base. We can therefore choose the polynomial degree according to the regularity required by the application and use width to increase approximation accuracy. At cubic degree this gives continuous first and second derivatives at arbitrary depth, together with algebraic ray-intersection equations of degree at most three for a single hidden layer.

We return to the two neurons that trace a square at degree one (\figref{fig:two-neurons}). Keeping their weights and biases fixed, successive integrations round the corners of the square as the curve approaches the circle. We can equally retain the triangle wave and increase the width. Every finite curve then remains polygonal, yet both sequences converge to the same circle. At every stage of either construction, replacing the activation by sine recovers the circle exactly.

\section{Conclusion}\label{sec:conclusion}

A fixed realization determines a unique sinusoidal limit. The limiting function alone determines neither the finite-degree representations nor the rate at which they approach it. Even at identical depth and width, equivalent realizations can differ in their response to the same activation perturbation.

For any reference activation preserved by an affine substitution, functional equivalence of the original and transformed networks is the zero-perturbation case of our general transfer identity. The identity remains exact even when the perturbation breaks the symmetry that established their equivalence. For Euler splines, a prescribed scalar convergence bound across degrees determines an entire space of perturbations that must be eliminated exactly. The resulting minimum-width laws establish how a scalar normalization absorbable at every individual degree changes the complexity of realizing this invariance from linear to quadratic.

Repeated integration couples increasing polynomial regularity with increasing accuracy of approximation to sine. The freedom of realization allows us to separate the two. For the image with which we began, a single cubic representation can approximate the intensities, the gradient and the Laplacian of a given sinusoidal field simultaneously to arbitrary accuracy, retaining its polynomial degree and network depth.

The relationship between Euler spline networks and sinusoidal networks holds at two levels. For every fixed realization, increasing the polynomial degree yields the corresponding sinusoidal network in the limit. At the level of represented functions, the relationship is stronger. For every positive degree $p$, the $C^{p-1}$ closure of degree-$p$ Euler spline networks on compact boxes contains every sinusoidal network of the same depth.

\begingroup
\renewcommand{\bibfont}{\small\raggedright}
\setlength{\bibsep}{3pt plus 1pt}

\endgroup
\clearpage
\onecolumn
\appendix
\renewcommand{\sectionprefix}{Appendix~}

\section{Euler splines and the sinusoidal limit}\label{app:scalar}

\subsection{Integration, phase and polynomial pieces}\label{app:integration}

For a zero-mean $2\pi$-periodic wave $f$, let $\mathcal I f$ be its periodic primitive of mean zero. Subtracting the mean of any primitive gives the same function. The recurrence and its action on sine are
\[
\begin{aligned}
\sigma_{p+1}(z)&=(\mathcal I\sigma_p)\left(z+\frac{\pi}{2}\right),\\
\frac{d}{dz}\sin z&=\sin\left(z+\frac{\pi}{2}\right),&
(\mathcal I\sin)(z)&=\sin\left(z-\frac{\pi}{2}\right).
\end{aligned}
\]

The sign wave has jumps at $\pi\mathbb Z$. Away from the knots, successive differentiation gives
\[
\sigma_p^{(r)}(z)=\sigma_{p-r}\left(z+\frac{r\pi}{2}\right),
\qquad 0\le r\le p.
\]

For $r<p$ this identity extends continuously across the knots. For $r=p$ the right side is a shifted square wave. Thus $\sigma_p$ has degree $p$ on the intervals separated by $\pi\mathbb Z-p\pi/2$, and the first jumps occur in derivative $p$. In particular,
\[
\setlength{\arraycolsep}{1.35pt}
\begin{array}{ccccccccc}
\text{\small triangle}&&\text{\small quadratic}&&\text{\small cubic}&&&&\text{\small degree }p\\[4pt]
C^0&\to&C^1&\to&C^2&\to&\cdots&\to&C^{p-1}.
\end{array}
\]

The waves are odd and satisfy $f(z+\pi)=-f(z)$, as follows also from the series below. Consequently they are symmetric about $\pi/2$. The square wave is positive on $(0,\pi)$. If $\sigma_p$ is positive there, then $\sigma_{p+1}$ increases on $(-\pi/2,\pi/2)$ and decreases on $(\pi/2,3\pi/2)$. Oddness gives the same positivity for $\sigma_{p+1}$ and proves by induction that $\sigma_p(\pi/2)$ is its peak.

For example, on $[-\pi/2,\pi/2]$ the triangle has slope $\pi/4$. The cubic has third derivative $-\pi/4$ in the interior, is odd and has zero slope at $\pi/2$. Hence
\[
\sigma_1(z)=\frac{\pi}{4}z,\qquad
\sigma_3(z)=\frac{\pi}{24}\left(3\left(\frac{\pi}{2}\right)^2z-z^3\right),
\qquad D_3=\frac{\pi^4}{96}.
\]

With $L$ hidden layers and an affine readout, composition preserves $C^{p-1}$ regularity. On a compact box, preactivations are bounded and meet only finitely many knot values at each layer. On each current piece, subdividing by the polynomial inequalities for these knot intervals makes the next activation a polynomial of its input. Assign a knot shared by adjacent intervals to either one, since the values agree. An affine combination preserves the degree bound and a degree-$p$ composition multiplies it by at most $p$. Induction from the affine input gives degree at most $p^L$ on the resulting pieces.

\subsection{The signed Fourier coefficients}\label{app:fourier}

The integral of $\sin(mz)$ over $(0,\pi)$ gives the sine coefficient of the normalized square wave,
\[
\frac{2}{\pi}\int_0^\pi\frac{\pi}{4}\sin(mz)\,dz
=\frac{1-(-1)^m}{2m}.
\]

The series takes the midpoint value zero at a jump. We can first integrate the series in $L^2$ on one period. The resulting coefficients are absolutely summable, so all subsequent integrations and translations are termwise. A shift that restores the fundamental acts differently on the higher frequencies,
\[
\setlength{\arraycolsep}{3pt}
\begin{array}{ccccc}
&\mathclap{\text{\small integration}}&&\mathclap{\text{\small phase alignment}}&\\[4pt]
\sin z&\longrightarrow&-\cos z&\longrightarrow&\sin z\\[6pt]
\sin(3z)&\longrightarrow&-\dfrac{1}{3}\cos(3z)
&\longrightarrow&-\dfrac{1}{3}\sin(3z)\\[8pt]
\sin(5z)&\longrightarrow&-\dfrac{1}{5}\cos(5z)
&\longrightarrow&+\dfrac{1}{5}\sin(5z).
\end{array}
\]

For positive odd $m$, write $s_m(z)=\sin(mz)$ and $\chi(m)=\sin(m\pi/2)$. One step multiplies $s_m$ by $\chi(m)/m$. Since the initial coefficient is $1/m$, after $p$ steps we have, with $n=p+1$,
\[
\begin{aligned}
\sigma_p(z)&=\sum_{m\ \mathrm{odd}}\frac{\chi(m)^p}{m^n}s_m(z)\\
&=\sin z+\frac{(-1)^p}{3^n}\sin(3z)+\frac{1}{5^n}\sin(5z)
+\frac{(-1)^p}{7^n}\sin(7z)+\cdots.
\end{aligned}
\]

At the peak, $s_m(\pi/2)=\chi(m)$ supplies one more sign. Thus $D_p=\sum_{m\ \mathrm{odd}}\chi(m)^n/m^n$. The height $D_p$ varies with degree even though the coefficient of $\sin z$ stays one.

\subsection{The scalar remainder}\label{app:scalar-remainder}

We take the $C^r$ norm to be the maximum of the suprema of all partial derivatives of orders zero through $r$, componentwise for vector fields. Differentiating $s_m$ at most $r$ times costs at most $m^r$. For $p>r$ the differentiated series converge absolutely. For each fixed odd cutoff $M\ge3$,
\[
\left\|\sum_{\substack{m\ge M\\m\ \mathrm{odd}}}
\frac{\chi(m)^p}{m^n}s_m\right\|_{C^r(\mathbb R)}
\le \sum_{m\ge M}m^{r-n}
\le \frac{M^{r+2}}{M^n}\sum_{m\ge M}\frac{1}{m^2}.
\]

The last inequality uses $n-r\ge2$. Taking $M=3$ proves uniform convergence through any fixed derivative order. Taking $M=7$ leaves exactly the third and fifth terms displayed in \statementref{Theorem}{thm:signed-asymptotics}, with remainder $O_{C^r}(7^{-n})$. The constant depends on $M$. The limit in width in \statementref{Section}{sec:payoff} requires the separate argument of \statementref{Appendix}{app:fixed-degree}.

\section{Signed propagation through a fixed network}\label{app:propagation}

\subsection{Computing the profiles}\label{app:profiles}

At a fixed input $x$, write the pointwise first variation at a reference activation $\rho$ in direction $\phi$ as
\[
\Phi_\rho[\phi](x)=
\left.\frac{d}{d\epsilon}F[\rho+\epsilon\phi](x)\right|_{\epsilon=0}
\]
whenever the derivative exists. For $\rho=\sin$ we abbreviate $\Phi_{\sin}$ by $\Phi$. Write the sine realization as
\[
h_0=x,\qquad z_\ell=W_\ell h_{\ell-1}+b_\ell,\qquad
h_\ell=\sin z_\ell,\qquad F_\infty=v^\top h_L+v_0.
\]

All activations act componentwise. Varying the common activation to $\sin+\epsilon\phi$ changes each hidden state in two ways. A perturbation reaches the layer from its predecessors, and the layer contributes its own perturbation. Differentiating at zero gives
\[
\dot h_0=0,\qquad
\dot h_\ell=J_\ell\dot h_{\ell-1}+\phi(z_\ell),\qquad
J_\ell=\operatorname{diag}(\cos z_\ell)W_\ell.
\]

For the pointwise first variation at a fixed input $x$, continuity of $\phi$ at the unperturbed scalar preactivations suffices. Indeed, if the preceding state is differentiable at zero, then $z_\ell^\epsilon\to z_\ell$, and hence
\[
\epsilon\phi(z_\ell^\epsilon)=\epsilon\phi(z_\ell)+o(\epsilon).
\]

Starting from $h_0=x$, induction gives the stated recurrence. The spatial estimates of \statementref{Appendix}{app:proof-signed-asymptotics} use the smooth harmonic directions of \statementref{Theorem}{thm:signed-asymptotics}.

For the reverse computation set $g_L=v$ and $g_{\ell-1}=J_\ell^\top g_\ell$. Substitution in $v^\top\dot h_L$ yields
\[
\Phi[\phi](x)=
\left.\frac{d}{d\epsilon}F[\sin+\epsilon\phi](x)\right|_{\epsilon=0}
=\sum_{\ell=1}^{L}g_\ell(x)^\top\phi(z_\ell(x)).
\]

In particular $\Phi_m=\Phi_{\sin}[s_m]=\Phi[s_m]$. The same $z_\ell$ and $g_\ell$ give all harmonic profiles. The spatial derivatives follow by differentiating this finite sum. A single harmonic of the activation argument can therefore produce a field with many spatial frequencies.

\subsection{Proof of \statementref{Theorem}{thm:signed-asymptotics}}\label{app:proof-signed-asymptotics}

Fix a compact box $\Omega$, a derivative order $r$ and a compact set of base parameters at fixed architecture. We first separate the effect of the scalar remainder from the interaction of the two leading waves. Put
\[
a=\frac{(-1)^p}{3^n},\qquad b=\frac{1}{5^n},\qquad
q_{a,b}=\sin+a s_3+b s_5,\qquad T_p=\sigma_p-q_{a,b}.
\]

\statementref{Appendix}{app:scalar} gives $\|T_p\|_{C^r(\mathbb R)}=O(7^{-n})$. Every intermediate state for either activation is bounded uniformly in $C^r(\Omega)$ by induction over the layers. Indeed, the affine parameters are bounded and the chain rule involves only finitely many products of derivatives of the input and activation up to order $r$.

For preactivations $u$ and $u'$ at the same layer of the two networks, write
\[
\sigma_p(u)-q_{a,b}(u')
=T_p(u)+(u-u')\int_0^1 q'_{a,b}(u'+t(u-u'))\,dt .
\]

Products are componentwise. The chain rule bounds the first term by $C\|T_p\|_{C^r}$. The integral is uniformly bounded in $C^r$ since the first $r+1$ derivatives of $q_{a,b}$ are bounded for small $a,b$. Thus the difference at this layer is bounded by $C\big(\|T_p\|_{C^r}+\|u-u'\|_{C^r}\big)$. The first preactivations coincide. Induction and the affine readout give
\[
F[\sigma_p]-F[q_{a,b}]=O_{C^r(\Omega)}(7^{-n}).
\]

Only the smooth part $q_{a,b}$ required a derivative of order $r+1$. The argument therefore includes $p=r+1$.

The map $(a,b,x)\mapsto F[q_{a,b}](x)$ is smooth. Its second derivatives in $(a,b)$ and their spatial derivatives up to order $r$ are bounded on the compact sets in question. Taylor expansion at $(0,0)$ and the first variation in \numberref{app:profiles} give
\[
F[q_{a,b}]-F_\infty
=a\Phi_3+b\Phi_5+O_{C^r(\Omega)}\big((|a|+|b|)^2\big).
\]

The largest quadratic scale is $3^{-2n}=9^{-n}$, smaller than the scalar remainder scale $7^{-n}$. This proves the claimed expansion with uniform constants.

The same proof applies to a single fixed trigonometric perturbation $\phi$. If $\varphi_p=\sin+\alpha_p\phi+T_p$, with $\alpha_p\to0$ and $T_p\to0$ in $C^r$, then
\[
F[\varphi_p]-F_\infty
=\alpha_p\Phi[\phi]
+O_{C^r(\Omega)}\left(|\alpha_p|^2+\|T_p\|_{C^r}\right).
\]

This is the propagation estimate used in \statementref{Theorem}{thm:spectral-control}.

\subsection{Proof of \statementref{Corollary}{cor:sharpness}}\label{app:proof-sharpness}

After multiplication by $(-1)^p3^n$, the network error converges in $C^r(\Omega)$ to $\Phi_3$. Its norm therefore has order $\Theta(3^{-n})$ precisely when $\Phi_3$ is nonzero somewhere on $\Omega$. If $\Phi_3$ vanishes identically, multiplication of the original error by $5^n$ gives the limit $\Phi_5$. When both vanish, only the stated remainder remains.

To establish generic nonvanishing, fix an input $x_*\in\Omega$ and a nonzero trigonometric polynomial $\phi$. The number $\Phi[\phi](x_*)$ is real analytic in the affine parameters. It is not identically zero. Set the weights into the last hidden layer to zero, choose a bias $t$ with $\phi(t)\ne0$ for one neuron and let the readout select that neuron. Its response is exactly $\phi(t)$.

For completeness, a nonzero real analytic function on Euclidean space has a null zero set. In one variable its zeros are isolated. In higher dimensions choose a last coordinate at which the restriction to the other coordinates is nonzero somewhere. By induction the restriction vanishes on a null set. Outside that set the one-dimensional slices are nonzero analytic functions, so the assertion follows by integration on bounded boxes. Consequently the parameters giving an identically vanishing profile lie in a null set. The nonvanishing condition is open by continuity and dense by full measure. This applies to every fixed $s_m$, including the harmonic $s_R$ in \statementref{Theorem}{thm:spectral-control}.

\section{Equivalent realizations and spectral control}\label{app:spectral-control}

\emph{Proof of \statementref{Proposition}{prop:activation-transfer} in \statementref{Section}{sec:perturbation-transfer}.} Write $\beta_\ell$ for the original bias of layer $\ell$ to distinguish it from the shifts $b_j$. For any scalar activation $f$, define the recombined states recursively by
\[
\begin{aligned}
y_0&=x,\\
t_\ell&=W_\ell y_{\ell-1}+\beta_\ell,\\
H_{\ell,i,j}&=f(a_jt_{\ell,i}+b_j),\\
y_{\ell,i}&=c+\sum_{j=1}^w\gamma_j H_{\ell,i,j}=U[f](t_{\ell,i}).
\end{aligned}
\]

The following affine map absorbs the recombination. Indeed, for weights $W$ and bias $\beta$,
\[
(Wy_\ell+\beta)_k
=\sum_{i,j}W_{ki}\gamma_j H_{\ell,i,j}
+\beta_k+c\sum_i W_{ki}.
\]

Each copy in the next layer receives a scaled and shifted version of this affine expression. The first layer applies the scales and shifts directly to the original preactivations. The same recombination formula applies to the final readout. All resulting parameters depend only on the original affine maps and the substitution $U$. Induction over the hidden layers gives
\[
\widetilde F[f]=F[U[f]]
\]
at unchanged depth. Since $U[\rho]=\rho$,
\[
U[\rho+\psi]=U[\rho]+P[\psi]=\rho+P[\psi].
\]

Combining these identities proves \hyperref[prop:activation-transfer]{the proposition}. The kernel identity follows from $U[f+\eta]-U[f]=P[\eta]$ for every $f$.

For every reference activation $\rho$ preserved by $U$, every direction $\phi$ and every nonzero $\epsilon$, the transfer identity gives
\[
\frac{\widetilde F[\rho+\epsilon\phi]-\widetilde F[\rho]}{\epsilon}
=\frac{F[\rho+\epsilon P[\phi]]-F[\rho]}{\epsilon}.
\]

At each input $x$ the two limits exist together and, whenever defined, satisfy
\[
\widetilde\Phi_\rho[\phi](x)=\Phi_\rho[P[\phi]](x).
\]

For $\rho=\sin$ and continuous $\phi$, the function $P[\phi]$ is continuous, so \statementref{Appendix}{app:profiles} establishes existence at every input.

\subsection{From phase to first variation}\label{app:phase}

The arithmetic mean of the two shifts $\pm b$ acts on $s_m$ by multiplication by $\cos(mb)$. Dividing by the fundamental response $\cos b$ gives the sine-preserving pair of \statementref{Section}{sec:freedom}. In particular,
\[
\begin{aligned}
S_\delta[s_1]&=s_1,\\
S_\delta[s_3]&=\frac{\cos(3\delta)}{\cos\delta}s_3
=(1-4\sin^2\delta)s_3,\\
\left.\frac{d}{d\epsilon}F[S_\delta[s_1+\epsilon s_3]]
\right|_{\epsilon=0}&=(1-4\sin^2\delta)\Phi_3.
\end{aligned}
\]

The phase changes the derivative continuously while the field at zero remains fixed. For the two realizations in \figref{fig:phase} with nonzero phase, the first responses are
\[
\begin{array}{c|rrrr}
\text{Phase}&s_1&s_3&s_5&s_7\\[3pt]
\hline
\frac{\pi}{4}&s_1&-s_3&-s_5&s_7\\[5pt]
\frac{\pi}{6}&s_1&0&-s_5&-s_7
\end{array}
\]

Applying these multipliers to \statementref{Appendix}{app:scalar} gives the expansions in \statementref{Section}{sec:equivalent-realizations}. The scalar orders are sharp because $s_3$ and $s_5$ have positive supremum norm on every interval of positive length. At $\delta=\frac{\pi}{6}$ we have the exact identity
\[
S_{\frac{\pi}{6}}[s_1+\epsilon s_3]=s_1
\qquad\text{for all }\epsilon.
\]

A zero first variation of a field alone would still allow a quadratic term at scale $9^{-n}$, larger than $11^{-n}$. Removing the harmonic from the activation precludes every such interaction. The same reasoning applies to each additional harmonic removed.

\subsection{Separation of the degree scales}\label{app:separation}

Let $U[0]$ be a real constant. The class of substitutions for the two minimum-width theorems is
\[
U[f](z)=U[0]+P[f](z),\qquad
P[f](z)=\sum_{j=1}^w\gamma_j f(a_jz+b_j),
\]
with real parameters independent of $p$ and $U[s_1]=s_1$. Constant offsets cancel in differences. The exact error under fundamental normalization is
\[
U[\sigma_p]-s_1
=P[\sigma_p-s_1]
=\sum_{\substack{m\ge3\\m\ \mathrm{odd}}}
\frac{\chi(m)^p}{m^n}P[s_m].
\]

For a fixed substitution, the $C^r$ norm of $P$ as an operator on bounded $C^r$ functions is at most $\sum_j|\gamma_j|\max(1,|a_j|^r)$. If $M$ is the first surviving overtone, \statementref{Appendix}{app:scalar-remainder} gives
\[
\chi(M)^p M^n\big(U[\sigma_p]-s_1\big)
=P[s_M]+O_{C^r}\left(\left(\frac M{M+2}\right)^n\right).
\]

A nonzero finite sum of sines with affine arguments cannot vanish on an interval of positive length, by analyticity. Thus for each fixed $r$ the scalar error has order $\Theta(M^{-n})$ there. Conversely, if all responses below $R$ vanish, the tail estimate with cutoff $R$ gives the required bound. In particular,
\[
\|U[\sigma_p]-s_1\|_{C^0(I)}=O(R^{-n})
\quad\Longleftrightarrow\quad
P[s_m]=0\quad(3\le m<R,\ m\text{ odd}).
\]

For $R=3$ this imposes no conditions beyond sine preservation. Necessity follows already from values, and sufficiency holds in every fixed $C^r$ norm as $p$ increases.

\subsection{Choosing the phases and weights}\label{app:phase-grid}

To select the first harmonic, weight the symmetric shifts by their fundamental response. The product-to-sum identity displays the one term that must survive,
\[
\begin{aligned}
2\cos b\cos b&=1+\cos(2b),\\
2\cos b\cos(3b)&=\cos(2b)+\cos(4b),\\
2\cos b\cos(5b)&=\cos(4b)+\cos(6b),\\
&\ \vdots\\
2\cos b\cos(mb)&=\cos((m-1)b)+\cos((m+1)b).
\end{aligned}
\]

Set $L_*=(R+1)/2=w+1$ and let $b_j=-\pi/2+j\pi/L_*$ for $0\le j<L_*$. The endpoint $j=0$ has zero weight. The remaining phases occur in opposite pairs, with a central zero phase when $w$ is odd. The mean of the even frequency $2k$ over the grid is
\[
C_{L_*}(k)=\frac{1}{L_*}\sum_{j=0}^{L_*-1}\cos(2kb_j)
=\begin{cases}
(-1)^k,&L_*\mid k,\\
0,&L_*\nmid k.
\end{cases}
\]

Indeed the corresponding complex sum is $(-1)^k$ times the average of a geometric progression with ratio $\exp(2\pi i k/L_*)$. The sine terms cancel by symmetry. Hence
\[
U_R[s_m]=\left(C_{L_*}\left(\frac{m-1}{2}\right)
+C_{L_*}\left(\frac{m+1}{2}\right)\right)s_m .
\]

At $m=1$ the first term is one and the second zero. For odd $3\le m<R$ both terms vanish. At $m=R$ the second term is $(-1)^{(R+1)/2}=-\chi(R)$. The grid specializes to
\[
U_3[f]=f,\qquad
U_5[f]=S_{\frac{\pi}{6}}[f],\qquad
U_7[f]=\frac12\left(f+S_{\frac{\pi}{4}}[f]\right).
\]

\subsection{Proof of \statementref{Theorem}{thm:spectral-control}}\label{app:proof-spectral-control}

The Euler spline contributes the sign $\chi(R)^p$ and the realization contributes $-\chi(R)$. With $n=p+1$, their product is $-\chi(R)^n$. Thus the first two possible scales in the scalar error are separated by
\[
U_R[\sigma_p]-\sin
=-\frac{\chi(R)^n}{R^n}s_R
+O_{C^r(\mathbb R)}((R+2)^{-n}).
\]

Apply \statementref{Appendix}{app:proof-signed-asymptotics} with $\phi=s_R$. Since $R^2>R+2$ for $R\ge3$, the quadratic term is absorbed in the remainder. We obtain the expansion of \statementref{Theorem}{thm:spectral-control}, with sharpness and genericity from \numberref{app:proof-sharpness}. Here $R$ is fixed, as are the underlying architecture and derivative order.

For $U_R$, the realization at the beginning of \hyperref[app:spectral-control]{this appendix} uses unit slopes, zero offset and the phases and weights of \numberref{app:phase-grid}. With sine the recombined state equals the original state at every layer. With $\sigma_p$ the same parameters implement $F[U_R[\sigma_p]]$.

\section{Coefficient recovery and the exact width laws}\label{app:width-laws}

\subsection{Proof of \statementref{Theorem}{thm:fundamental-width}}\label{app:proof-fundamental-width}

Fix $R=2q+3$ and consider the general substitution of \numberref{app:separation}. For the sine inputs used in the cancellation criterion, replacing a negative slope $a$ by $-a$ and changing $(b,\gamma)$ to $(-b,-\gamma)$ preserves the contribution. Slope zero and the offset contribute only constants. For a fixed $m$, the remaining frequencies $ma$ for distinct positive slopes are independent on an interval of positive length. Indeed, differentiating a linear combination of complex exponentials at an interior point gives a Vandermonde system in their distinct frequencies, including zero and the negative frequencies.

Sine preservation fixes the unit-slope component at $m=1$. At every odd $3\le m<R$ the cancellation criterion forces the unit-slope component to vanish. Label its $k$ phases and weights by $b_j,\gamma_j$. We have
\[
\sum_{j=1}^{k}\gamma_j s_m(z+b_j)=
\begin{cases}
s_1(z),&m=1,\\
0,&m=3,5,\ldots,2q+1.
\end{cases}
\]

Replacing $z$ by $z+\pi/(2m)$ gives the same identities for the cosines. Let $\widehat f_m=\pi^{-1}\int_0^{2\pi} f(z)\sin(mz)\,dz$. On the span of the odd sines and cosines below $R$, evaluation of the translated sum at $\pi/2$ now gives
\[
\sum_{j=1}^{k}\gamma_j f\left(\frac{\pi}{2}+b_j\right)=\widehat f_1 .
\]

For the two sample points of \figref{fig:invisible}, the wave $f=s_1+s_3+s_5$ satisfies $f(z)\sin z=\sin^2(3z)$. It vanishes at both points and its first sine coefficient is one. For arbitrary phases, take
\[
f(z)=\sin z\prod_{j=1}^k\cos^2(z-b_j).
\]

The square of each cosine is the sum of a constant and a wave of frequency two. The highest frequency is $2k+1$, and the identity $f(z+\pi)=-f(z)$ excludes every even frequency. Thus for $k\le q$ the sampling rule must hold on this wave. Yet
\[
\begin{aligned}
f\left(\frac{\pi}{2}+b_j\right)&=0,\qquad j=1,\ldots,k,\\
\widehat f_1&=\frac{1}{\pi}\int_0^{2\pi}
\sin^2z\prod_{j=1}^k\cos^2(z-b_j)\,dz>0 .
\end{aligned}
\]

The integrand is positive away from finitely many zeros. This contradiction proves $k\ge q+1$. The grid of \numberref{app:phase-grid} uses exactly $q+1$ unit-slope copies and works in each fixed $C^r$ norm. The lower bound already follows from function values. This proves \statementref{Theorem}{thm:fundamental-width}.

\subsection{The correction at the peak}\label{app:peak-correction}

At the peak every odd harmonic contributes its sign $\chi(m)$. Subtracting $D_p\sin$ from $\sigma_p$ gives the exact series
\[
\begin{aligned}
D_p(\bar\sigma_p-\sin)
&=\sum_{\substack{m\ge3\\m\ \mathrm{odd}}}
  \frac{\chi(m)^p}{m^n}\big(s_m-\chi(m)s_1\big)\\
&=\frac{(-1)^p}{3^n}(s_3+s_1)
 +\frac{1}{5^n}(s_5-s_1)
 +\frac{(-1)^p}{7^n}(s_7+s_1)+\cdots.
\end{aligned}
\]

Here $D_p=1+O(3^{-n})$, so division changes the first two terms by $O_{C^r}(9^{-n})$ in total. The proof in \statementref{Appendix}{app:propagation} gives the corresponding signed expansion of the field with $\Phi[s_m-\chi(m)s_1]$ in place of $\Phi_m$ for $m=3,5$.

For the first cancellation, the identity from \statementref{Section}{sec:freedom} reads
\[
\frac13\sum_{j=-1}^{1}(s_1+\epsilon s_3)
\left(\frac z3+\frac{2\pi j}{3}\right)=\epsilon s_1(z).
\]

Subtract this average from $S_{\pi/6}$. Since all the waves used here change sign under a shift by $\pi$, moving the outer phases by half a period yields
\[
\begin{aligned}
\bar U_5[f](z)&=S_{\frac{\pi}{6}}[f](z)\\
&\quad+\frac13\left[
 f\left(\frac z3-\frac{\pi}{3}\right)-f\left(\frac z3\right)
 +f\left(\frac z3+\frac{\pi}{3}\right)\right].
\end{aligned}
\]

On harmonic $m$ the second group contributes
$\frac13(2\cos(m\pi/3)-1)\sin(mz/3)$. The two groups thus act as follows.
\[
\begin{array}{c|ccc}
 &s_1&s_3&s_5\\[3pt]
\hline
\text{Two copies of slope }1&s_1&0&-s_5\\[4pt]
\text{Three copies of slope }\frac13&0&-s_1&0\\[4pt]
\hline
\bar U_5&s_1&-s_1&-s_5
\end{array}
\]

In particular $\bar U_5[s_3+s_1]=0$ and $\bar U_5[s_5-s_1]=-(s_5+s_1)$. The surviving error is
\[
\bar U_5[\bar\sigma_p]-\sin
=-\frac{1}{5^n}(s_5+s_1)+O_{C^r(\mathbb R)}(7^{-n}).
\]

\subsection{Separation into reciprocal slopes}\label{app:reciprocal-slopes}

Align the odd harmonics at the peak by putting
$\psi_m(z)=\sin(mz-(m-1)\pi/2)=\chi(m)s_m(z)$. Each $\psi_m(\pi/2)=1$. For any sine-preserving affine substitution, constant offsets cancel in differences, giving
\[
D_p\big(U[\bar\sigma_p]-s_1\big)
=\sum_{\substack{m\ge3\\m\ \mathrm{odd}}}
\frac{\chi(m)^n}{m^n}\big(U[\psi_m]-U[\psi_1]\big).
\]

Since $D_p\to1$, the separation argument of \numberref{app:separation} gives error $O(R^{-n})$ exactly when $U[\psi_m]=s_1$ for every positive odd $m<R$.

For odd $R\ge3$, let
\[
V_R=\operatorname{span}\{s_1,s_3,\ldots,s_{R-2}\}.
\]

On this space, the two projections of \statementref{Section}{sec:projections} have kernels
\[
\begin{aligned}
\ker\Pi
&=\operatorname{span}\{s_m:3\le m<R,\ m\text{ odd}\},\\[6pt]
\ker\bar\Pi
&=\operatorname{span}\{s_m-\chi(m)s_1:3\le m<R,\ m\text{ odd}\}.
\end{aligned}
\]

In each case the displayed generators are linearly independent, since each contains a distinct overtone with coefficient one. Both kernels therefore have dimension $(R-3)/2$.

For a sine-preserving affine substitution $U=c+P$, we have $U[\psi_m]-U[\psi_1]=\chi(m)P[s_m-\chi(m)s_1]$. The separation of decay scales in \numberref{app:separation} and the unit-peak calculation above therefore give, for either pair $(\tau_p,\Pi_*)$ of \statementref{Section}{sec:projections},
\[
\|U[\tau_p]-s_1\|_{C^0(I)}=O(R^{-n})
\quad\Longleftrightarrow\quad
\ker\Pi_*\subseteq\ker(P|_{V_R}).
\]

Since $P[s_1]=s_1-c\not\equiv0$, the kernel of $P$ on $V_R$ is a proper subspace. The prescribed kernel has codimension one, so the inclusion forces equality. Conversely, equality implies the required cancellations and hence the scalar bound. The explicit zero-offset constructions realize the projections themselves.

Under unit-peak normalization, the component at frequency one for input $s_d$ must be $\chi(d)s_1$. Only slope $1/d$ can produce it. Write the contribution of this group as $T_d[f](z/d)$, where $T_d[f](t)=\sum_j\gamma_j f(t+b_j)$ sums just the translations in that group. Independence of frequencies for each fixed input $s_m$ gives
\[
T_d[s_m](t)=
\begin{cases}
\chi(d)\sin(dt),&m=d,\\
0,&m\ne d
\end{cases}
\qquad (m<R,\ m\text{ odd}).
\]

As in \numberref{app:proof-fundamental-width} these equations also give the cosine responses. At $t=\pi/2$, the two factors $\chi(d)$ multiply to one. Each group must therefore recover its own sine coefficient on the entire space of odd frequencies below~$R$,
\[
\sum_j\gamma_j f\left(\frac{\pi}{2}+b_j\right)=\widehat f_d .
\]

\subsection{An invisible wave for the \texorpdfstring{$d$}{d}th coefficient}\label{app:invisible-wave}

The largest odd multiple of $d$ below $R$ is $(2h_d-1)d$. Set $N=dh_d$. We construct a wave with this highest allowed multiple and a nonzero $d$th coefficient by first constructing a wave of degree $N$.

Suppose a group has $k<N$ copies. Put
\[
g(z)=\sin\left((N-k)z+\sum_{j=1}^k b_j\right)
\prod_{j=1}^k\cos(z-b_j).
\]

Each sample point $\pi/2+b_j$ is a zero. In the product-to-sum expansion, only the choice of the positive frequency increment in all $k$ factors reaches frequency $N$. The phases cancel there. The lowest possible signed frequency $N-2k$ is strictly greater than $-N$, so $\widehat g_N=2^{-k}$.

To transfer this coefficient, multiply by a trigonometric polynomial,
\[
Q(z)=\frac{\sin(Nz)}{\sin(dz)}
=\sum_{j=0}^{h_d-1}\exp\big(i(h_d-1-2j)dz\big),
\qquad f(z)=g(z)Q(z).
\]

The finite sum gives the continuous extension at the zeros of $\sin(dz)$. For instance, for $d=3$ and $h_d=2$ the multiplier is $2\cos(3z)$ and $2\cos(3z)\sin(3z)=\sin(6z)$. In general $f$ retains the sampling zeros, its highest frequency is $2N-d=(2h_d-1)d<R$, and
\[
g(z+\pi)=(-1)^N g(z),\qquad Q(z+\pi)=(-1)^{N-d}Q(z).
\]

Since $d$ is odd, $f(z+\pi)=-f(z)$. The sampling rule must apply to $f$, yet
\[
\widehat f_d=\frac{1}{\pi}\int_0^{2\pi}g(z)Q(z)\sin(dz)\,dz
=\widehat g_N=2^{-k}>0 .
\]

This proves the lower bound $k\ge dh_d$ separately for each required slope. For $d=1$ it gives exactly the bound in \statementref{Theorem}{thm:fundamental-width}.

\subsection{Simultaneous attainment and proof of \statementref{Theorem}{thm:peak-width}}\label{app:proof-peak-width}

For each odd $d<R$, use slope $1/d$, let $L_d=d(h_d+1)$ and put
\[
b_{dj}=-\frac{\pi}{2}+\frac{j\pi}{L_d},\qquad
\gamma_{dj}=\frac{2\chi(d)}{L_d}\cos(db_{dj}),
\qquad 0\le j<L_d .
\]

Since $d$ is odd, $\cos(db_{dj})$ vanishes precisely when $j$ is a multiple of $h_d+1$. Omitting the $d$ zero weights leaves $dh_d$ copies. For the other phases, reflection cancels the sine terms in the phase sum. The multiplier on $\sin(mz/d)$ in this group is
\[
\frac{\chi(d)}{L_d}\sum_{j=0}^{L_d-1}
\left(\cos((m-d)b_{dj})+\cos((m+d)b_{dj})\right).
\]

For odd $m<R$ we have $0<m+d<2L_d$, since $R\le (2h_d+1)d$. Also $|m-d|<2L_d$. By \numberref{app:phase-grid} only $m-d=0$ survives, with multiplier $\chi(d)$. Consequently the sum of all groups,
\[
\bar U_R[f](z)=\sum_{\substack{1\le d<R\\d\ \mathrm{odd}}}
\sum_{j=0}^{L_d-1}\gamma_{dj}f\left(\frac zd+b_{dj}\right),
\]
satisfies every condition in \numberref{app:reciprocal-slopes}. The $d=1$ group is exactly $U_R$. The other groups supply the fundamental corrections.

The lower bound and construction coincide. Counting by groups and then by odd multiples gives
\[
\bar W(R)=\sum_{\substack{d<R\\d\ \mathrm{odd}}}dh_d
=\sum_{\substack{m<R\\m\ \mathrm{odd}}}\sum_{d\mid m}d,
\qquad
\bar W(R+2)-\bar W(R)=\sum_{d\mid R}d .
\]

In a minimum-width substitution every copy belongs to a required group. No copy of slope $1/R$ remains available to supply the fundamental from $s_R$. The response at $R$ is therefore nonzero and the separation argument gives order $\Theta(R^{-n})$ in each fixed $C^r$ norm. For $R=5$ the unit-slope group needs two neurons and the group of slope $1/3$ needs three.

Write $m=kd$ in the divisor sum and group the terms by the odd cofactor $k$. For fixed $k$, the admissible divisors $d$ are the first $h_k$ positive odd integers. Their sum is $h_k^2$. Since $h_1=W(R)$, we obtain the exact identities
\[
\begin{aligned}
\bar W(R)
&=\sum_{\substack{1\le k<R\\k\ \mathrm{odd}}}
  \;\sum_{\substack{1\le d<R/k\\d\ \mathrm{odd}}}d
=\sum_{\substack{1\le k<R\\k\ \mathrm{odd}}}h_k^2,\\[6pt]
\frac{\bar W(R)}{W(R)^2}
&=\sum_{\substack{1\le k<R\\k\ \mathrm{odd}}}
  \left(\frac{h_k}{h_1}\right)^2.
\end{aligned}
\]

For each fixed positive odd $k$, the count $h_k=R/(2k)+O(1)$ gives $h_k/h_1\to 1/k$, the amplitude of harmonic $k$ in the original square wave. For $h_k>0$, the largest odd multiple of $k$ below $R$ is $k(2h_k-1)$, so $kh_k\le k(2h_k-1)\le R-1=2h_1$. Taking $h_k=0$ for $k\ge R$, the squared ratios are bounded by $4/k^2$. Dominated convergence and Parseval's identity therefore give
\[
\lim_{\substack{R\to\infty\\R\ \mathrm{odd}}}
\frac{\bar W(R)}{W(R)^2}
=\sum_{k\ \mathrm{odd}}\frac{1}{k^2}
=\frac{1}{\pi}\int_0^{2\pi}\sigma_0(z)^2\,dz
=\frac{\pi^2}{8}.
\]

The first phase-aligned integration in \statementref{Appendix}{app:fourier} gives the same sum at the peak of the triangle. The sign of each coefficient is canceled by the value of its harmonic there,
\[
D_1=\sigma_1\left(\frac{\pi}{2}\right)
=\sum_{k\ \mathrm{odd}}\frac{\chi(k)^2}{k^2}
=\sum_{k\ \mathrm{odd}}\frac{1}{k^2}.
\]

For the remainder, squaring the count gives $h_k^2=R^2/(4k^2)+O(R/k)$ uniformly for $k<R$. The errors sum to $O(R\log R)$, and extending the leading sum to infinity contributes $O(R)$. Hence
\[
\bar W(R)=\frac{R^2}{4}\sum_{k\ \mathrm{odd}}\frac{1}{k^2}
+O(R\log R)
=\frac{\pi^2}{32}R^2+O(R\log R).
\]

Both minima concern one real affine substitution fixed across degrees. They also give optimal width multipliers for transformations required to work at the same depth for every architecture, since these include a single hidden neuron. A given deep network can have additional cancellations, as \statementref{Corollary}{cor:sharpness} illustrates. The theorems make no per-layer minimality claim for arbitrary deep realizations or for substitutions chosen separately at each degree.

\section{Fixed degree and polynomial restriction}\label{app:fixed-degree}

\subsection{The full set of surviving frequencies}\label{app:surviving-frequencies}

Take $R=2w+1$ and the unit-slope grid of \numberref{app:phase-grid}. We can read the entire spectrum from the two cosine averages there. The two integers $(m-1)/2$ and $(m+1)/2$ are consecutive. At most one is divisible by $w+1\ge2$. The multiplier is zero unless this happens, and otherwise its absolute value is one. Apart from the fundamental the surviving indices and multipliers are
\[
m=2k(w+1)\pm1,\qquad
U_{2w+1}[s_m]=(-1)^{k(w+1)}s_m,\qquad k\ge1 .
\]

For example,
\[
\begin{array}{c|ccc}
\text{Copies }w&\text{First pair}&\text{Second pair}&\text{Third pair}\\[3pt]
\hline
2&5,\ 7&11,\ 13&17,\ 19\\
3&7,\ 9&15,\ 17&23,\ 25\\
4&9,\ 11&19,\ 21&29,\ 31
\end{array}
\]

The leading-term estimate at fixed $R$ does not give a uniform bound as $R$ increases. Instead fix $p$ and $0\le r<p$. Write $s=p+1-r\ge2$. Summing over the entire odd tail would give only $O(w^{1-s})$. Each surviving pair contributes at most $2[k(2w+1)]^{-s}$ because its lower index is $k(2w+1)+(k-1)$. Consequently,
\[
\begin{aligned}
\|U_{2w+1}[\sigma_p]-\sin\|_{C^r(\mathbb R)}
&\le 2\sum_{k=1}^{\infty}\frac{1}{[k(2w+1)]^s}\\
&=\frac{2}{(2w+1)^s}\sum_{k=1}^{\infty}\frac{1}{k^s}.
\end{aligned}
\]

All lower derivatives satisfy the same bound. The sum is independent of $w$.

\subsection{Proof of \statementref{Corollary}{cor:fixed-degree}}\label{app:proof-fixed-degree}

Put $\varphi_w=U_{2w+1}[\sigma_p]$. After recombination each layer has its original output dimension. The scalar estimate bounds $\varphi_w$ uniformly in $C^r$ and the base affine maps are fixed. By the chain rule, the preactivations of any prefix with activation $\varphi_w$ are uniformly bounded in $C^r(\Omega)$, including their values. This bound can depend on the given network, $p$, $r$ and $\Omega$.

Let $F^{(\ell)}$ use $\varphi_w$ in the first $\ell$ hidden layers and sine in the remaining ones. In the difference $F^{(\ell)}-F^{(\ell-1)}$ the two networks have the same input $z_\ell$ to activation $\ell$. Hence the difference at that layer is
\[
\delta_\ell=(\varphi_w-\sin)(z_\ell),
\qquad \|\delta_\ell\|_{C^r(\Omega)}\le C_\ell(w+1)^{-s}.
\]

Let $G_\ell$ be the remaining network, including its affine readout. Its activations are sine, so it is a fixed smooth function. The segments joining the two possible states at layer $\ell$ lie in a common compact box. With $h=\sin(z_\ell)$ the output difference is
\[
F^{(\ell)}-F^{(\ell-1)}
=\int_0^1 DG_\ell(h+t\delta_\ell)\,\delta_\ell\,dt .
\]

Derivatives of $G_\ell$ through order $r+1$ are bounded on this box. The product and chain rules bound the right side in $C^r$ by a constant times $\|\delta_\ell\|_{C^r}$. Summing over the fixed depth proves \statementref{Corollary}{cor:fixed-degree}. At fixed $p$ the same representation can be implemented with $\bar\sigma_p$ by multiplying the outgoing weights of each hidden layer by $D_p$ once. This gain is independent of $w$.

At $p=1$ the estimate is uniform in value. Applying it to both coordinates of the curve in the \hyperref[sec:introduction]{introduction} gives uniform convergence of the polygonal curves to the circle. At $p=3$ it controls the first two derivatives as well. In two dimensions the error of the Laplacian is bounded by twice the $C^2$ error.

\subsection{Polynomial restriction and intersection}\label{app:polynomial-restriction}

Let a one-hidden-layer graph be given by $F(x)=v_0+\sum_j v_j\sigma_p(w_j^\top x+b_j)$. On a ray
\[
x(\eta)=x_0+\eta d_x,\qquad a(\eta)=a_0+\eta d_a,
\]
write the $j$th phase as $\alpha_j+\eta\beta_j$, where $\alpha_j=w_j^\top x_0+b_j$ and $\beta_j=w_j^\top d_x$. Constant phases contribute constants, including when a phase lies exactly at a knot. For $\beta_j\ne0$, keep the finitely many crossing parameters in the segment,
\[
\eta=\frac{k\pi-p\pi/2-\alpha_j}{\beta_j},\qquad k\in\mathbb Z .
\]

Sorting the union of crossings with the endpoints gives the common partition. On each open interval every activation is a polynomial of degree at most $p$ in $\eta$. By continuity its polynomial agrees with the field contribution at both endpoints. Summing and subtracting the affine ray height proves \statementref{Proposition}{prop:polynomial-restriction} in \statementref{Section}{sec:polynomial-structure}. At degree three the residual has degree at most three. Roots at common endpoints are counted once. A vanishing residual polynomial gives an interval of intersections.

For one or two copies per original neuron, the cubic knots in the original phase coordinate $t=z/\pi$ are $\mathbb Z+\frac12$ and $\mathbb Z+\{\frac13,\frac23\}$, respectively. These follow from the shifts $0$ and $\pm\pi/6$. Increasing the number of copies can add crossings without increasing the degree. With additional hidden layers the general bound of \statementref{Appendix}{app:scalar} is $p^L$.

\setlength{\textfloatsep}{8pt}

\section{Direct training and differential supervision (E1--E3)}\label{app:direct-training}

The principal contribution of this paper is theoretical. The experiments in \statementref{Appendices}{app:direct-training}--\numberref{app:cubic-width} examine the practical implications of the representation and test the quantitative predictions of the theory. They are not intended to establish a benchmark ranking of activation functions.

\subsection{Paired design}\label{app:paired-design}

E1 and E2 compare sine and the unit-fundamental cubic $\sigma_3$ at equal size. Each network has four hidden layers of width 256 and a scalar affine readout. Each hidden layer applies its activation at phase $z=30a$ for affine output $a$. We use one copy per neuron. For each task and seed (0, 1, 2), both fits start from identical tensors and use the same samples. Each has its own Adam optimizer, with a constant learning rate of $10^{-4}$ and no gradient clipping. We run 2,000 FP32 updates with TF32 disabled and report the last iterate. The objective is compiled, with sampling and optimization outside the compiled graph.

The cubic uses the polynomial in \statementref{Appendix}{app:integration}, with the right-hand piece selected at a knot. The first two derivatives agree there. Differentiating a Hessian-dependent loss with respect to the parameters can reach the third derivative, which jumps. The analytical backward pass recomputes the local coordinate from the saved phase. The {training protocol} specifies the implementation and initialization.

\subsection{Three descriptions of the same field}\label{app:field}

The common analytical field for E1a and E2 is
\[
f(x,y)=\frac{1+xy}{4}+\frac12\sin(\pi x)\sin(\pi y)
+\frac18\sin(4\pi x)\sin(5\pi y),
\qquad (x,y)\in[-1,1]^2 .
\]

On each update E1a and E2a draw 1,024 points uniformly in the square. E1a minimizes the mean squared value error. E2a minimizes the mean squared Euclidean gradient error. To fix the additive constant we evaluate $F(x,y)-F(0,0)+1/4$. E2b uses the Laplacian in the interior and values on the boundary, as detailed in \numberref{app:equations}.

We evaluate all three reconstructions on the same inclusive $256\times256$ grid. Each column gives a root mean square error. For the gradient we use the Euclidean norm and for the Hessian the Frobenius norm, counting both mixed entries. The convergence experiments in \statementref{Appendices}{app:signed-predictions}--\numberref{app:cubic-width} instead measure sampled maxima, including all derivatives up to the specified order.

\begin{table}[!t]
\centering\small\renewcommand{\arraystretch}{1.15}%
\setlength{\tabcolsep}{3pt}
\appendixtable{app:direct-training}
\caption{Recovery of the analytical field and its derivatives. Entries give the mean and sample standard deviation computed from the three recorded per-seed errors.}\label{tab:field}
\begin{tabular*}{\linewidth}{@{\extracolsep{\fill}}llrrrr@{}}
\toprule
Supervision & Model & Field & Gradient & Hessian & Laplacian \\
\midrule
Values (E1a) & SIREN & $0.002420\pm 0.001350$ & $0.07717\pm 0.02713$ & $6.240\pm 1.025$ & $6.196\pm 1.021$ \\
Values (E1a) & Cubic & $0.001695\pm 0.000377$ & $0.06651\pm 0.00956$ & $6.312\pm 0.624$ & $6.269\pm 0.632$ \\
Gradient (E2a) & SIREN & $0.003486\pm 0.000641$ & $0.04134\pm 0.00438$ & $1.244\pm 0.099$ & $1.241\pm 0.096$ \\
Gradient (E2a) & Cubic & $0.003322\pm 0.000784$ & $0.03918\pm 0.00370$ & $1.216\pm 0.085$ & $1.217\pm 0.082$ \\
Poisson (E2b) & SIREN & $0.019174\pm 0.002745$ & $0.06435\pm 0.01483$ & $0.975\pm 0.325$ & $0.970\pm 0.325$ \\
Poisson (E2b) & Cubic & $0.018990\pm 0.000147$ & $0.05714\pm 0.00812$ & $0.943\pm 0.178$ & $0.937\pm 0.183$ \\
\bottomrule
\end{tabular*}
\end{table}

For the cubic the mean Laplacian error is 6.269 under value supervision and 0.937 under Poisson supervision. The corresponding mean field errors run in the opposite direction, from 0.001695 to 0.018990. The ordering of the two activations varies across seeds. In E2a the SIREN has the smaller gradient error in two pairs, yet the cubic has the smaller mean.

For the separate image experiment E1b we average $4\times4$ blocks of the unit-range Cameraman image and fit the $128\times128$ intensities at pixel centers with common shuffled batches of 1,024. PSNR uses unclipped predictions and unit range. SSIM uses a valid $7\times7$ uniform window and sample covariance. Mean image RMS errors were 0.017599 for the SIREN and 0.016026 for the cubic. Mean SSIM was $0.96097\pm 0.00412$ and $0.96482\pm 0.00503$, respectively, with sample standard deviations across seeds. The three paired PSNR gains for the cubic were 1.544, 0.575 and 0.422 dB. The {paired measurements} include all individual scores, learning histories and resource measurements.

\subsection{Equation residual and solution accuracy}\label{app:equations}

We use $\mathcal L=\Delta$ in E2b and $\mathcal L=\Delta+4\pi^2$ in E2c. In each case we fit the Dirichlet problem with source $g=\mathcal L f$ and boundary data $f$. We sample 1,024 uniform interior points and 256 independent coordinates on each of the four edges per update. The loss is
\[
\frac{\langle(\mathcal L F-g)^2\rangle_{\rm int}}{M_{\mathcal L}}
+\frac{\langle(F-f)^2\rangle_{\rm bdry}}{1/12}.
\]

The denominators are the mean squares of the source and boundary data. For Poisson, $M_\Delta=\frac{\pi^4}{4}(1+(41/8)^2)$. For Helmholtz, $M_{\Delta+4\pi^2}=\pi^4(10/9+(1+(37/8)^2)/4)+197\pi^2/80$. E2c reuses the E2b initial tensors and sampling stream. The operator, source and associated normalization change together.

We evaluate the interior residual on the $254\times254$ grid remaining after the perimeter is removed. Boundary RMS uses 256 inclusive points per edge. The solution and gradient errors use the full grid of \numberref{app:field}.

\begin{table}[!t]
\centering\small\renewcommand{\arraystretch}{1.15}%
\setlength{\tabcolsep}{3pt}
\appendixtable{app:direct-training}
\caption{Mean RMS errors over three seeds. The first two error columns measure the quantities in the differential objective and the last two measure the recovered solution.}\label{tab:equations}
\begin{tabular*}{\linewidth}{@{\extracolsep{\fill}}llrrrr@{}}
\toprule
Problem & Model & Interior & Boundary & Field & Gradient \\
\midrule
Poisson (E2b) & SIREN & 0.96542 & 0.004213 & 0.019174 & 0.06435 \\
Poisson (E2b) & Cubic & 0.93330 & 0.004844 & 0.018990 & 0.05714 \\
Helmholtz (E2c) & SIREN & 0.97314 & 0.005735 & 0.019982 & 0.13162 \\
Helmholtz (E2c) & Cubic & 0.79166 & 0.002815 & 0.021267 & 0.14574 \\
\bottomrule
\end{tabular*}
\end{table}

The change in the operator matters when interpreting the residual. With $e=F-f$, the Helmholtz residual is $\Delta e+4\pi^2e$. Its two terms can compensate. For every E2c seed the cubic had smaller interior and boundary errors while the SIREN had smaller field and gradient errors. The {Helmholtz measurements} and {numerical protocol} give the individual comparisons.

\subsection{FanDisk. Geometry of the zero set}\label{app:fandisk}

The input was a point cloud without normals. The reference mesh supplied evaluation geometry only. The F02 comparison used seed 42, five hidden layers of width 256 and 264,449 trainable parameters per network. The hidden phases use the same factor of 30 as in E1 and E2. The models shared their initial checkpoint and each used one activation per neuron. We centered the cloud at its mean and divided by its largest absolute centered coordinate.

At each update we drew 20,000 points on the surface $S$, 20,000 near it $N$ and 20,000 uniformly in $B=[-1.1,1.1]^3$. A near point is a surface sample perturbed by Gaussian noise scaled by its distance to its 50th neighbor. For F02 we used the off-diagonal Weingarten objective of FlatCAD \citep{flatcad2025} with its \href{https://github.com/Musialski-Research-Group/flatcad/blob/623ca3bf6ee334e077dcd23e658463b761525d5e/configs/train_odw.yaml}{published loss weights} and \href{https://github.com/Musialski-Research-Group/flatcad/blob/623ca3bf6ee334e077dcd23e658463b761525d5e/src/train.py\#L177-L186}{curvature schedule}. With $\langle\cdot\rangle$ denoting a sample mean, the objective was
\[
\begin{aligned}
\mathcal L_i={}&7000\langle |F|\rangle_S
 +600\langle\exp(-100|F|)\rangle_B\\
&+50\left\langle\left|\|\nabla F\|_2-1\right|\right\rangle_{N\cup S}
 +\lambda_i\left\langle\left|\mathbf u^\top\nabla^2 F\,\mathbf v\right|\right\rangle_N .
\end{aligned}
\]

At each near point the normalized gradient defines the normal. Projecting a Gaussian vector onto the tangent plane and normalizing gives $\mathbf u$. The normalized cross product of the normal and $\mathbf u$ gives $\mathbf v$. Each model supplies its own field, and the frame is held fixed during differentiation. The curvature term is evaluated by a Hessian-vector product.

At zero-based step $i$ we evaluate the piecewise-linear schedule through $(0,10),(0.2,10),(0.5,0.001),(1,0)$ at $\max(0,i-1)/10000$. This accounts for updating the weight after the optimizer step. Training used 10,000 FP32 Adam updates at $5\times10^{-5}$ with gradient norm clipping at 10 and a compiled objective. Mesh extraction used the last iterate at resolution 256.

FlatCAD centers each extracted mesh independently and scales its maximum extent to one. Each call samples 100,000 points on each mesh and compares neighbors in both directions. The F1 threshold is 0.005. Means and ranges over three evaluation calls describe sampling variability for each fixed mesh. The original-coordinate one-way distance uses 32,768 area-weighted reference samples, seed 504, and triangles of the matched component. Closure requires two incident faces per edge. We report the Euler characteristic of the largest component by face count.

F01 used eager execution without the curvature term. F02 used the compiled objective with the curvature schedule above. Each comparison has one paired training seed. The two changes between studies preclude a separate estimate of the effect of curvature supervision.

\begin{table}[!t]
\centering\small\renewcommand{\arraystretch}{1.15}%
\setlength{\tabcolsep}{3pt}
\appendixtable{app:direct-training}
\caption{FanDisk reconstruction. The one-way distance is in the original coordinates. F1 and its range use three evaluations of each fixed mesh. The last column gives the Euler characteristic of the largest component.}\label{tab:fandisk}
\begin{tabular*}{\linewidth}{@{\extracolsep{\fill}}llrrrrr@{}}
\toprule
Study & Model & One-way mean & F1 & F1 range & Components & Euler char. \\
\midrule
F01 & SIREN & 0.000434 & 0.754530 & 0.00053 & 2 & $-128$ \\
F01 & Cubic & 0.000413 & 0.577804 & 0.00148 & 2 & $-298$ \\
F02 & SIREN & 0.0004149 & 0.968531 & 0.001038 & 1 & 2 \\
F02 & Cubic & 0.0004605 & 0.968691 & 0.000619 & 1 & 2 \\
\bottomrule
\end{tabular*}
\end{table}

The F01 cubic has a smaller one-way mean distance than the F02 cubic. The cutaways explain why this can coexist with a much lower F1. A reference sample can lie near the reconstructed surface even when the field contains additional interior sheets. Two-way distances also sample those sheets.

\begin{figure}[!tbp]
\centering
\begin{subfigure}[t]{0.49000\linewidth}\vspace{0pt}
\centering
\includegraphics[width=\linewidth]{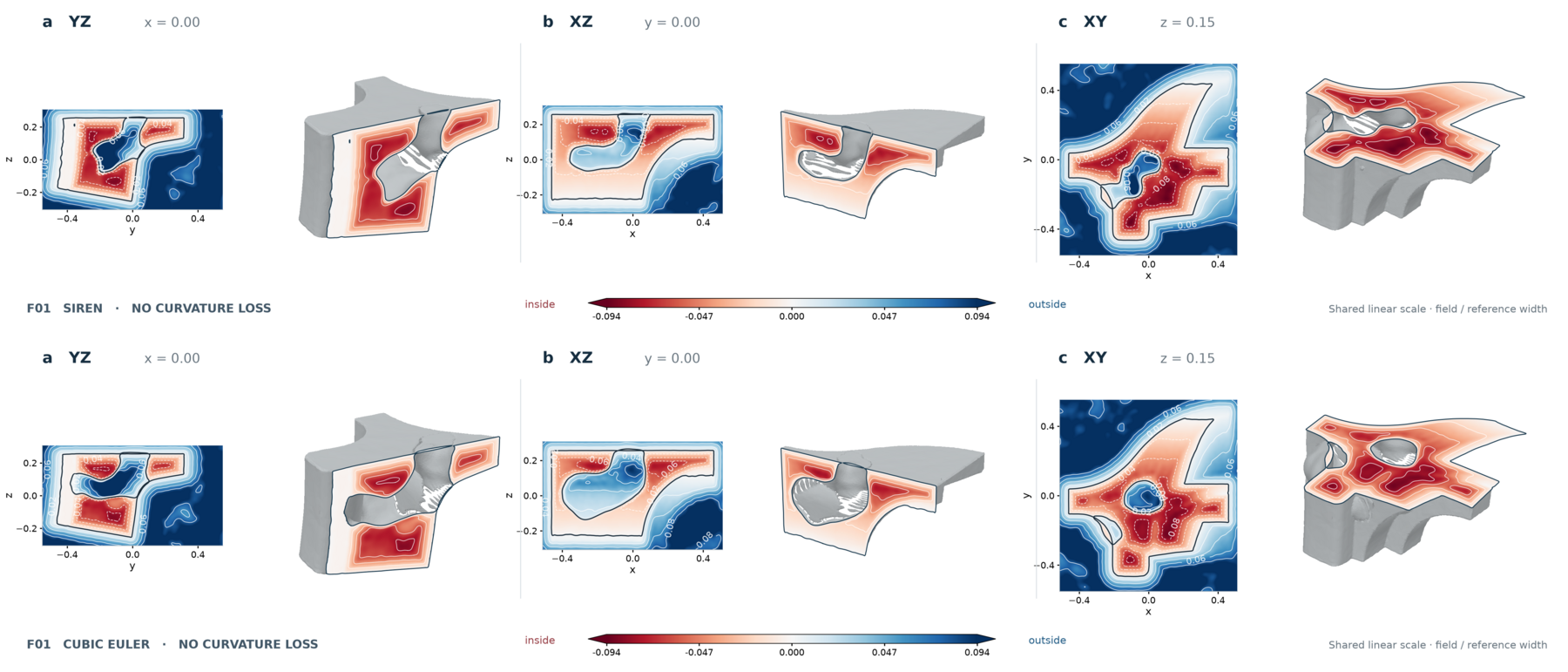}
\caption{F01, without curvature supervision. Field scale $\pm0.093912$.}\label{fig:fandisk-f01}
\end{subfigure}\hfill%
\begin{subfigure}[t]{0.49000\linewidth}\vspace{0pt}
\centering
\includegraphics[width=\linewidth]{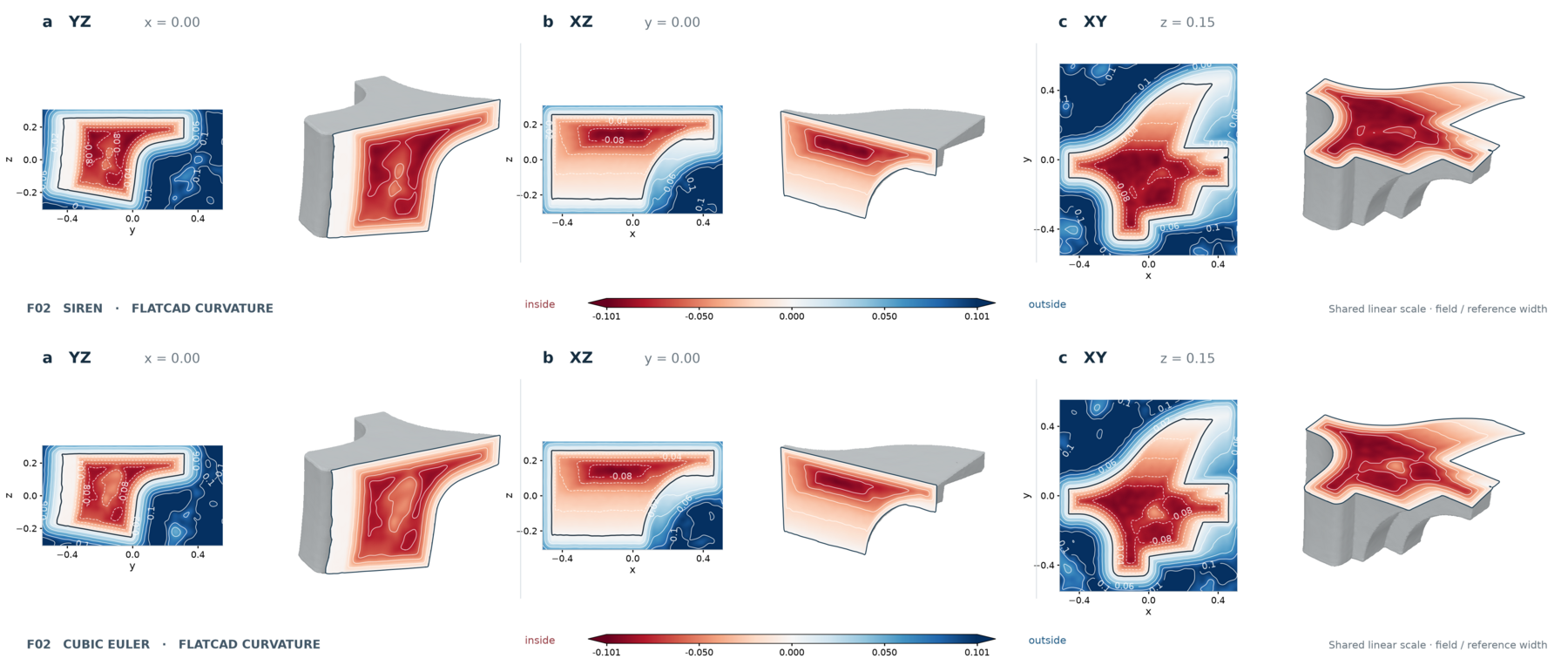}
\caption{F02, with curvature supervision. Field scale $\pm0.100543$.}\label{fig:fandisk-f02}
\end{subfigure}
\caption{Direct FanDisk fits in the same sections. Contour spacing is 0.02 in both studies. Compare activations within each study using the shared field scale.}\label{fig:fandisk-direct}
\end{figure}

Both F02 meshes are closed. Their F1 difference of 0.000160 falls below either evaluation range. The SIREN and cubic Chamfer-L1 distances were 0.0025499 and 0.0025620, and their Chamfer-L2 distances were 0.000007832 and 0.000007880. The {F01 record} and {F02 record} give the full mesh measurements, training curves and implementation details.

\section{Signed network predictions (E4--E5)}\label{app:signed-predictions}

\subsection{The reference and the measured error}\label{app:measured-error}

For each cubic network fitted in E1a we keep its learned affine parameters in every layer. Replacing the cubic by $\sigma_p$ gives $F_p$ and replacing it by sine gives its limit $F_\infty$. The independently fitted SIREN enters a different comparison in \statementref{Appendix}{app:cubic-width}.

On the inclusive $256\times256$ grid $G$ of \statementref{Appendix}{app:direct-training} we measure the largest absolute component of the error through order~$r$,
\[
\|u\|_{r,G}=\max_{x\in G}\max_{|\alpha|\le r}|\partial^\alpha u(x)|,
\qquad 0\le r\le2 .
\]

Write $\Delta F_p=F_p-F_\infty$, $A_p=(-1)^p3^{-n}\Phi_3$ and $B_p=5^{-n}\Phi_5$, with $n=p+1$. We evaluate both profiles at the sine limit by perturbing all four hidden layers. We subtract the signed predictions componentwise before taking maxima. This retains the alternating sign of the third contribution and the persistent sign of the fifth.

\subsection{From cubic degree to the asymptotic regime}\label{app:asymptotics}

E4a follows each frozen realization at degrees 3 through 12 and 16. \statementref{Theorem}{thm:signed-asymptotics} predicts that $(-1)^p3^n\Delta F_p$ approaches $\Phi_3$. At degree 16 the relative discrepancy through second order was 0.0397\%--0.0444\% across the three seeds. For each seed we repeated the evaluation at the largest sampled discrepancy through order two. At 170 decimal digits the rescaled component changed by at most $1.52\times10^{-5}$. The {E4a measurements} give the full sweep and pointwise checks.

E5 measures the accuracy of the signed expansion at finite degree. For each seed we divide the norms of $\Delta F_p-A_p$ and $\Delta F_p-A_p-B_p$ by $\|\Delta F_p\|_{r,G}$ and average the resulting ratios. \statementref{Table}{tab:signed-errors} compares the degree used for direct training with the upper end of the fitting window in \statementref{Appendix}{app:attainment}.

\begin{table}[!t]
\begin{minipage}[t]{0.49\linewidth}\vspace{0pt}
\captionsetup{type=table}
\centering\small\renewcommand{\arraystretch}{1.15}%
\setlength{\tabcolsep}{3pt}
\appendixtable{app:signed-predictions}
\caption{Mean sampled error and fraction remaining after each signed subtraction. The order includes all lower derivatives.}\label{tab:signed-errors}
\begin{tabular*}{\linewidth}{@{\extracolsep{\fill}}lrrrr@{}}
\toprule
Degree & Order $r$ & \shortstack[r]{Original\\error} & \shortstack[r]{After\\third} & \shortstack[r]{After third\\and fifth} \\
\midrule
3 & 0 & 0.0127413 & 12.75\% & 3.23\% \\
3 & 1 & 0.227828 & 22.31\% & 10.71\% \\
3 & 2 & 18.5956 & 37.98\% & 21.58\% \\
12 & 0 & $5.6763\times 10^{-7}$ & 0.1166\% & 0.00138\% \\
12 & 1 & $1.09913\times 10^{-5}$ & 0.2052\% & 0.00372\% \\
12 & 2 & 0.000816642 & 0.3233\% & 0.00800\% \\
\bottomrule
\end{tabular*}
\end{minipage}\hfill%
\begin{minipage}[t]{0.49\linewidth}\vspace{0pt}
\captionsetup{type=table}
\centering\small\renewcommand{\arraystretch}{1.15}%
\setlength{\tabcolsep}{3pt}
\appendixtable{app:attainment}
\caption{Fitted bases over three seeds and three cumulative derivative orders. Each row gives the range of nine fits using the same degree window.}\label{tab:phase-bases}
\begin{tabular*}{\linewidth}{@{\extracolsep{\fill}}lrrr@{}}
\toprule
Error & \shortstack[r]{Predicted\\base} & \shortstack[r]{Measured\\minimum} & \shortstack[r]{Measured\\maximum} \\
\midrule
$\Delta F_p$ & 3 & 2.99658 & 3.00285 \\
$\Delta F_p-A_p$ & 5 & 4.97070 & 5.01732 \\
$\Delta F_p-A_p-B_p$ & 7 (bound) & 7.00755 & 7.16643 \\
$\Delta F_{p,\pi/4}$ & 3 & 2.99599 & 3.00254 \\
$\Delta F_{p,\pi/6}$ & 5 & 4.97395 & 5.01969 \\
\bottomrule
\end{tabular*}
\end{minipage}
\end{table}

At cubic degree the two terms account for the field values more closely than for its derivatives. The fraction remaining through order two ranges from 18.59\% to 25.32\% across the three seeds. At degree twelve the mean is 0.00800\%. The third and fifth contributions can also be distinguished by their decay rates, as shown in \statementref{Table}{tab:phase-bases}. The {signed measurements} give the componentwise prediction protocol.

\subsection{Depth and precision}\label{app:precision}

E4b uses the single-copy case $R=3$ of the sweep in \statementref{Appendix}{app:attainment}. We evaluate three networks of width three after 1, 2, 4, 8 and 16 hidden layers. Under both normalizations the fitted network bases were 3.000000 to six decimal places. This comparison uses nine spatial samples and separate fits for the two parities. It tests the decay base at fixed depths. The constants in \statementref{Theorem}{thm:signed-asymptotics} can depend on depth.

\section{Equal-width realizations and attainment of the width laws}\label{app:attainment}

\subsection{Equal width and common limit (E6)}\label{app:equal-width}

We replace each hidden neuron of the E4a sine realization by the symmetric pair of \statementref{Section}{sec:equivalent-realizations}. Both resulting networks have four hidden layers of width 512. Before spline substitution they agree with the original field through second order to within $4.70\times10^{-13}$ on the evaluation grid. We evaluate both shifted copies separately in double precision.

For each seed and derivative order we fit a line to the natural logarithm of the sampled norm against $n=p+1$ for degrees 8 through 12. A slope $b$ gives the fitted base $\exp(-b)$. Write $\Delta F_{p,\delta}=F[S_\delta[\sigma_p]]-F_\infty$ and retain the signed contributions $A_p,B_p$ of \statementref{Appendix}{app:signed-predictions}.

Two of these errors have nearly identical decay bases and opposite leading signs. Subtracting $A_p$ at the output reveals $B_p$. Canceling $s_3$ within each neuron at $\pi/6$ leaves $-B_p$ to leading order. For the pair at $\pi/4$ the leading term is $-A_p$. After subtraction of the appropriate leading term, the mean order-two discrepancy relative to its prediction norm falls from 42.67\% to 0.322\% for $\pi/4$ and from 61.54\% to 2.46\% for $\pi/6$ between degrees 3 and 12.

\statementref{Theorem}{thm:signed-asymptotics} gives an upper bound $O(7^{-n})$ after both terms have been subtracted. Smaller remainders can reach the precision of the subtraction. We excluded degree 16 from the fits and reevaluated the 27 components attaining the largest sampled remainders at 170 decimal digits. The largest relative change in a remainder was 6.69\%. The {precision study} concerns these selected components.

\subsection{Attainment under both normalizations (E7)}\label{app:two-normalizations}

Each centered grid in \statementref{Appendices}{app:spectral-control} and \numberref{app:width-laws} is held fixed across degrees. We use 256 points on the circle for the scalar comparison and the nine points of $\{-3/4,0,3/4\}^2$ for the three networks and five depths in \numberref{app:precision}. We fit orders zero through two separately on the even degrees $32,48,64,80$ and odd degrees $33,49,65,81$ at 170 decimal digits. The resulting 72 scalar and 1,080 network fits test the prescribed bases.

\begin{table}[!t]
\centering\small\renewcommand{\arraystretch}{1.15}%
\setlength{\tabcolsep}{3pt}
\appendixtable{app:attainment}
\caption{Copies per neuron and range of fitted network bases. Each range covers all seeds, depths, parities and derivative orders for one grid.}\label{tab:attainment}
\begin{tabular*}{\linewidth}{@{\extracolsep{\fill}}lrrrr@{}}
\toprule
$R$ & $W(R)$ & Unit fundamental & $\bar W(R)$ & Unit peak \\
\midrule
3 & 1 & 3.000000 & 1 & 3.000000 \\
5 & 2 & $4.999996\text{--}5.000004$ & 5 & $4.999995\text{--}5.000007$ \\
7 & 3 & $6.999916\text{--}7.000089$ & 11 & $6.999866\text{--}7.000115$ \\
9 & 4 & $8.999512\text{--}9.000399$ & 19 & $8.996529\text{--}9.004124$ \\
11 & 5 & $10.993685\text{--}11.005205$ & 32 & $10.996370\text{--}11.003022$ \\
13 & 6 & $12.990785\text{--}13.007733$ & 44 & $12.993334\text{--}13.005643$ \\
\bottomrule
\end{tabular*}
\end{table}

With five copies per neuron, the unit-fundamental grid attains base eleven and the unit-peak grid attains base five. The largest relative deviation from a prescribed base across all 1,152 fits was 0.07089\%, for unit fundamental at base 13, depth 16 and order two. All 144 selected repeats at 200 digits agreed to the 42 digits recorded. The {full comparison} and {numerical conventions} document attainment by the explicit grids. The minima over all admissible substitutions follow from \statementref{Appendix}{app:width-laws}.

\section{Cubic approximation and ray intersection (E8)}\label{app:cubic-width}

\subsection{Increasing width at fixed degree}\label{app:width-sweep}

We freeze the independently trained E1a SIRENs. The cubic construction of \statementref{Section}{sec:fixed-degree} varies only the number of copies per neuron. For each of the three targets we use the grid and cumulative norm of \statementref{Appendix}{app:signed-predictions} to measure
\[
E_r(w)=\left\|F[U_{2w+1}[\sigma_3]]-F_\infty\right\|_{r,G},
\qquad r=0,1,2 .
\]

\statementref{Corollary}{cor:fixed-degree} gives the powers $4-r$ at cubic degree. Including the zero-weight endpoint, the phase grid has $w+1$ samples. To examine the dependence on this count we scale each error by $(w+1)^{4-r}$.

\begin{table}[!t]
\centering\small\renewcommand{\arraystretch}{1.15}%
\setlength{\tabcolsep}{3pt}
\appendixtable{app:cubic-width}
\caption{Mean sampled maxima across three seeds and the same means scaled by the predicted powers of the phase count.}\label{tab:width-sweep}
\begin{tabular*}{\linewidth}{@{\extracolsep{\fill}}lrrrrrr@{}}
\toprule
$w$ & $E_0$ & $E_1$ & $E_2$ & $(w+1)^4 E_0$ & $(w+1)^3 E_1$ & $(w+1)^2 E_2$ \\
\midrule
1 & 0.01251 & 0.2225 & 19.19 & 0.2002 & 1.780 & 76.74 \\
2 & 0.001588 & 0.04976 & 6.670 & 0.1286 & 1.343 & 60.03 \\
4 & 0.0001348 & 0.008948 & 2.037 & 0.08428 & 1.119 & 50.94 \\
8 & $7.792\times 10^{-6}$ & 0.001428 & 0.6154 & 0.05112 & 1.041 & 49.84 \\
16 & $6.463\times 10^{-7}$ & 0.0002052 & 0.1775 & 0.05398 & 1.008 & 51.30 \\
32 & $4.053\times 10^{-8}$ & $2.690\times 10^{-5}$ & 0.04699 & 0.04806 & 0.9666 & 51.17 \\
\bottomrule
\end{tabular*}
\end{table}

For the four largest widths the scaled second-order errors lie between 49.8 and 51.3. For each seed the decay order is the negative slope of a linear fit of $\log E_r(w)$ against $\log(w+1)$. Over $w=8,16,32$ the mean orders and sample standard deviations are $4.046\pm 0.0614$, $3.058\pm 0.0303$ and $1.985\pm 0.0814$. Including all six widths gives 4.502, 3.193 and 2.121. The choice of window has the greatest effect on the value estimate. These finite samples support the predicted orders and leave their optimality open. The {width measurements} give the individual errors, and the {fit record} reports both windows. The right panel of \hyperref[fig:regimes]{the figure} in \statementref{Section}{sec:regimes} shows the unscaled errors averaged over the three seeds.

\subsection{A shallow relief and its polynomial intervals}\label{app:relief}

The ray experiment uses three SIRENs with one hidden layer of width 64 (seeds 401--403), fitted to a normalized relief of intersecting grooves at $128\times128$ pixel centers by minimizing the mean squared height error plus $0.001$ times the mean squared Euclidean gradient error. We retained the original sine fields, rays and clipping intervals and used one or two unit-fundamental cubic copies per neuron. The polynomial solver uses unit-peak pieces, so each outgoing weight includes $D_3$ once. The fixed degree makes this the same gain at both widths. See the {relief and normal detail}.

\figref{fig:ray} follows ray 5682 at $20^\circ$ for seed 401. The first intersection with the sinusoidal relief corresponds to the first intersection at both widths. In the displayed window, three internal knots partition the ray into four intervals at $w=1$, and five internal knots give six intervals at $w=2$.

\subsection{Corresponding intersections and first visibility}\label{app:visibility}

A ray can intersect the graph several times. To follow the displacement of one crossing, we merge the ordered lists of isolated roots for the sine and cubic residuals. For consecutive roots from different fields, let $\ell$ be their separation and $\eta_c$ their midpoint. For each residual $h$ use the bound $B_h=\sum_j |v_j|\beta_j^2\|\varphi''\|_\infty$ on $|h''|$ from the physical copies in \numberref{app:polynomial-restriction}. We require both derivatives to have the same strict sign at $\eta_c$ and each to satisfy
\[
|h'(\eta_c)|>\frac{\ell}{2}B_h+10^{-10}.
\]

The bound keeps the common sign throughout the interval. Each convex combination of the two residuals has a unique crossing there. We include all such matches, even hidden ones, and leave other roots unclassified for displacement. For visibility we instead compare the first hits on every ray hitting both surfaces.

\begin{table}[!t]
\centering\small\renewcommand{\arraystretch}{1.15}%
\setlength{\tabcolsep}{3pt}
\appendixtable{app:cubic-width}
\caption{Changes relative to the sine relief. Each view has 49,152 rays across three seeds per width. Counts are totals. Displacements are medians of the three per-seed medians of absolute changes in ray parameter.}\label{tab:visibility}
\begin{tabular*}{\linewidth}{@{\extracolsep{\fill}}lrrrrrrr@{}}
\toprule
View & $w$ & Matches & Displacement & Count changes & Hit changes & Shared hits & First-hit change \\
\midrule
$90^\circ$ & 1 & 49,152 & 0.00024518 & 0 & 0 & 49,152 & 0.00024518 \\
$90^\circ$ & 2 & 49,152 & 0.00003182 & 0 & 0 & 49,152 & 0.00003182 \\
$20^\circ$ & 1 & 46,681 & 0.00039107 & 56 & 9 & 45,339 & 0.00036564 \\
$20^\circ$ & 2 & 46,857 & 0.00005648 & 12 & 3 & 45,347 & 0.00005566 \\
$5^\circ$ & 1 & 100,759 & 0.00054540 & 618 & 65 & 42,121 & 0.00065646 \\
$5^\circ$ & 2 & 101,620 & 0.00008145 & 79 & 7 & 42,139 & 0.00007747 \\
\bottomrule
\end{tabular*}
\end{table}

A ray contributes to count changes if the number of intersections differs and to hit changes if it meets only one surface. At $5^\circ$, the two-copy field matched 101,620 of 101,784 reference roots. For {seed 401}, the largest {matched displacement} was 0.00311, yet the {first visible hit} shifted by as much as 0.375.
\end{document}